\documentclass[11pt]{article}

\usepackage[margin=1in]{geometry}
\usepackage[T1]{fontenc}
\usepackage{mathpazo}
\usepackage{amsmath,amsthm,amssymb}
\usepackage{booktabs,array,enumitem,microtype}
\usepackage{xcolor}
\usepackage{graphicx}
\usepackage{tikz}
\usetikzlibrary{calc,positioning,fit,arrows.meta}
\usepackage{aliascnt}
\usepackage[colorlinks=true, urlcolor=blue, linkcolor=blue, citecolor=magenta]{hyperref}
\usepackage{cleveref}

\allowdisplaybreaks
\newtheorem{theorem}{Theorem}[section]

\newaliascnt{proposition}{theorem}
\newtheorem{proposition}[proposition]{Proposition}
\aliascntresetthe{proposition}

\newaliascnt{lemma}{theorem}
\newtheorem{lemma}[lemma]{Lemma}
\aliascntresetthe{lemma}

\newaliascnt{corollary}{theorem}
\newtheorem{corollary}[corollary]{Corollary}
\aliascntresetthe{corollary}

\newaliascnt{fact}{theorem}
\newtheorem{fact}[fact]{Fact}
\aliascntresetthe{fact}

\theoremstyle{definition}
\newaliascnt{definition}{theorem}
\newtheorem{definition}[definition]{Definition}
\aliascntresetthe{definition}

\newaliascnt{remark}{theorem}
\newtheorem{remark}[remark]{Remark}
\aliascntresetthe{remark}

\crefname{theorem}{theorem}{theorems}
\Crefname{theorem}{Theorem}{Theorems}
\crefname{proposition}{proposition}{propositions}
\Crefname{proposition}{Proposition}{Propositions}
\crefname{lemma}{lemma}{lemmas}
\Crefname{lemma}{Lemma}{Lemmas}
\crefname{corollary}{corollary}{corollaries}
\Crefname{corollary}{Corollary}{Corollaries}
\crefname{fact}{fact}{facts}
\Crefname{fact}{Fact}{Facts}
\crefname{definition}{definition}{definitions}
\Crefname{definition}{Definition}{Definitions}
\crefname{remark}{remark}{remarks}
\Crefname{remark}{Remark}{Remarks}
\crefname{section}{section}{sections}
\Crefname{section}{Section}{Sections}
\crefname{subsection}{subsection}{subsections}
\Crefname{subsection}{Subsection}{Subsections}
\crefname{figure}{figure}{figures}
\Crefname{figure}{Figure}{Figures}

\renewcommand{\Pr}{\operatorname*{\mathbf{Pr}}}

\newcommand{\Acal}{\mathcal{A}}
\newcommand{\Dcal}{\mathcal{D}}
\newcommand{\Fcal}{\mathcal{F}}
\newcommand{\Gcal}{\mathcal{G}}
\newcommand{\Hcal}{\mathcal{H}}
\newcommand{\Lcal}{\mathcal{L}}
\newcommand{\Scal}{\mathcal{S}}
\newcommand{\Tcal}{\mathcal{T}}

\newcommand{\norm}[1]{\left\Vert#1\right\Vert}
\newcommand{\inp}[2]{\left\langle#1,#2\right\rangle}
\newcommand{\convex}{\operatorname{conv}}
\newcommand{\Prob}[1]{\text{Pr}\left[#1\right]}
\newcommand{\Ex}[1]{{\mathbb E}\left[#1\right]}
\newcommand{\Gauss}{\mathcal{N}}
\newcommand{\twr}{\operatorname{twr}}

\renewcommand{\tilde}{\widetilde}
\renewcommand{\bar}{\overline}

\title{Can Graph Neural Networks Learn Colorful $k$-Path?}
\author{
  Xingzhi Dai\\
  \texttt{2284560931@qq.com}
  \and
  Yaqiao Li\\
  \texttt{liyaqiao@suat-sz.edu.cn}
  \and
  Bingkai Lin\\
  \texttt{lin@nju.edu.cn}
  \and
  Yuekai Zhai\\
  \texttt{251275003@smail.nju.edu.cn}
}

\date{}

\begin{document}

\maketitle

\begin{abstract}
Many graph dynamic-programming algorithms update the state of each vertex
from the states of its neighbors, in the same local form as message passing
in graph neural networks. We ask whether this shared local update structure
is sufficient for a GNN to learn a dynamic-programming task from final labels
alone, without supervision of intermediate DP states. We study this question
for the colorful \(k\)-path problem. Given a \(k\)-colored graph and a vertex
\(v\), the goal is to decide whether there is a colorful path on \(k\)
vertices ending at \(v\). We analyze a Max-GNN initialized with random
Gaussian weights, followed by a fixed random ReLU feature map and a trainable
linear readout.

Our first result shows that, for a sufficiently large hidden dimension, the
random Max-GNN assigns different vectors to vertices with different local patterns. We formalize these patterns as Max neighborhood-unfolding types. Our second result shows that, after the random ReLU  map, the corresponding vectors of these types become linearly separable under arbitrary binary labels. Consequently,
for any \(L\ge1\) and any binary target function on the supported depth-\(L\)
types, a training sample containing every supported type is sufficient for
gradient descent on the final linear readout to eventually attain zero
training classification error and correctly classify every input whose
depth-\(L\) type is supported. The colorful \(k\)-path task is the special case
\(L=k-1\).
%Applications include colorful rooted-tree detection and finite-horizon reachability games. 
We also construct an explicit type-level target for which a tower dependence of the hidden width is unavoidable, even with trained intermediate layers and arbitrary real parameters. This width lower bound is unconditional.
\end{abstract}

\section{Introduction}
Graph neural networks (GNNs) \cite{gori2005new,scarselli2009graph} operate by maintaining and updating a series of latent vectors for each vertex across successive iterations. This message-passing mechanism enables the network to capture complex structural patterns, which serves as a foundation for learning global and local graph properties \cite{kipf2017semi, gilmer2017neural, hamilton2017inductive, xu2019how}. A central line of theoretical work studies the expressive power of message-passing GNNs~\cite{xu2019how,morris2019weisfeiler,grohe2021logic}.  It is now well understood that standard message passing is bounded by, and in many cases equivalent to, the one-dimensional Weisfeiler--Leman color-refinement procedure \cite{xu2019how,morris2019weisfeiler}. To bypass these limitations, higher-order GNNs have been developed to match stronger variants of the WL test \cite{morris2019weisfeiler}. Furthermore, recent logical characterizations provide a precise descriptive framework, delineating exactly which graph properties can be computed by bounded-depth GNN architectures \cite{grohe2021logic,grohe2024descriptive}.

These results explain what information message passing can represent, but they leave open a more algorithmic question: when can a GNN learn a graph algorithm from final labels alone?  A
natural setting in which this question arises is learning graph algorithms from input-output supervision. Many graph algorithms, and dynamic programming in particular, update a local state at each vertex as a function of the states of its neighbors.  This structure closely resembles the layer-wise update rule of
a message-passing GNN.  However, the algorithmic-alignment learning guarantee
of Xu et al.~\cite[Theorem~3.6(b)]{xu2020what} assumes sequential training
with correct intermediate module labels. This is stronger than the
supervision available in standard graph-learning settings, where one typically
observes only final node-level or graph-level labels.

We study the colorful $k$-path endpoint problem on graphs with no isolated
vertices.  The input is a graph
$G=(V,E)$ with a coloring $c:V\to[k]$, and a vertex is positive if it is the
endpoint of a simple path on $k$ vertices whose colors are exactly $[k]$:
\[
        f_k(G,c,v)
        =
        \mathbf 1\left[
        v \text{ is the endpoint of a colorful } k\text{-path}
        \right].
\]
This problem is an important component of the color-coding algorithm~\cite{alon1995color}.

Our architecture is a Max-GNN.  Each vertex starts from an embedding of its
color, and each layer updates the representation of a vertex from its
previous representation and the coordinate-wise maximum of the representations
of its neighbors.  After the random Max-GNN layers, we attach a fixed
random ReLU feature layer, and train only the final linear readout.  The formal
architecture is given in \Cref{sec:preliminaries}.

The relevant local objects are Max neighborhood-unfolding types.  These types
can be viewed as the finite summaries of rooted neighborhoods that are visible
to max-aggregation message passing.  Initially, a vertex is summarized only by
its color.  After one more round, its summary consists of its old summary and
the set of summaries appearing among its neighbors; this process is then
iterated.  Because max aggregation is insensitive to repeated identical
neighbors, the summary records only which neighbor types appear, not how many
times they appear.  In this sense, a type is the natural ``state'' of the
local dynamic program as seen by a Max-GNN.  The formal definition is given in
\Cref{sec:types}.

\paragraph{Main results.}
Our core contribution has two parts.
First, we show that the hidden message-passing layers of a randomly
initialized Max-GNN separate all Max unfolding types with high probability.

\begin{theorem}
\label{thm:unconditional_collision_avoidance_minimal}
Fix \(k\ge2\) and \(L\ge1\), and let \(N_r\) be the type-count
upper-bound sequence defined in \Cref{sec:types}. A random Gaussian Max-GNN
of hidden dimension
\[
        d\ge \exp(N_{L-1}^{O(1)})
\]
assigns distinct pre-activation vectors \(\mathbf h^{(L)}\) to distinct
depth-\(L\) Max unfolding types, with high probability. Here
\(\mathbf h^{(L)}\) combines the root and neighbor representations after
\(L-1\) linear updates, as defined in \Cref{sec:preliminaries}.
\end{theorem}

Building on this separation property, our second result shows that the
colorful-path labels become learnable from final labels alone by training only
one linear layer.  In fact, the learning statement is more general than this
particular task.

\begin{theorem}
\label{thm:informal_gd_succeeds_minimal}
For \(k\ge2\), on \(k\)-colored graphs with no isolated vertices, the depth-\((k-1)\) random
Max-GNN, followed by a scaled-bias fixed random ReLU layer and a trained linear readout, can learn the colorful \(k\)-path endpoint
classifier with high probability, provided the hidden dimensions are large
enough and the training sample contains every supported depth-\((k-1)\) Max
neighborhood-unfolding type.

More generally, for any \(L\ge1\), the same architecture learns any binary
target function defined on the supported depth-\(L\) Max neighborhood-unfolding types, provided the sample contains every supported
depth-\(L\) type.
\end{theorem}

\paragraph{Applications.}
The same frozen representation supports tasks beyond colorful paths by
changing only the readout. The following two corollaries inherit the random
initialization, width, training, and type-coverage conditions of
\Cref{thm:informal_gd_succeeds_minimal}, with quantitative bounds in
\Cref{thm:gd_succeeds_minimal}. They cover branching graph patterns and
planning against an opponent, respectively. The recurrences below establish
dependence on the local type; only final binary answers are supplied to the
learner, without intermediate states or update rules.

\begin{corollary}[Colorful rooted-tree detection]
\label{cor:colorful_tree_application}
Let \((T,r)\) be a fixed rooted tree on at most \(k\) vertices, of height
\(h\). On \(k\)-colored graphs with no isolated vertices, whether \(v\)
is the root of a colorful, not necessarily induced, copy of \(T\) is a
function of \(\tau_v^{(L)}\) for \(L\ge\max\{1,h\}\). It therefore
has the same final-label learning guarantee.
\end{corollary}
\begin{proof}
We show that the root label is determined by the depth-\(h\) type.
For an injective assignment \(\gamma:V(T)\to[k]\), let \(B_a(v)\)
indicate a copy of the subtree rooted at \(a\), with its prescribed
colors and \(a\) mapped to \(v\). Then
\[
 B_a(v)=\mathbf1\{c(v)=\gamma(a)\}\wedge
       \bigwedge_{b\text{ child of }a}
       \left(\bigvee_{u\in N(v)}B_b(u)\right).
\]
The branch witnesses are disjoint because their prescribed colors are
disjoint. Induction on subtree height proves type dependence; taking the
finite disjunction over \(\gamma\) gives the colorful-copy label. Deeper
types determine shallower types through their first components.
\end{proof}

Reachability games model the task of forcing a goal despite adversarial
choices, a basic problem in program verification and controller
synthesis~\cite{fijalkow2026games}. The finite-horizon version requires
reaching the goal within a prescribed number of moves and is solved by the
backward recurrence below~\cite[Section~1.3]{gradel2018logicgames}.

\begin{corollary}[Finite-horizon reachability games]
\label{cor:reachability_game_application}
On a given undirected graph with no isolated vertices, suppose each vertex
color specifies whether it is a target and which of two players chooses the
next neighbor. For a fixed \(L\ge1\), whether the first player can force a
target to be reached within \(L\) moves is a depth-\(L\) type function and
has the same final-label learning guarantee.
\end{corollary}
\begin{proof}
We identify the winning predicate after each number of moves. Write
\(T(v)\) for the target indicator and \(E(v)\) for the indicator that the
first player chooses. Set \(W_0(v)=T(v)\) and
\[
 W_{r+1}(v)=T(v)\vee
 \begin{cases}
   \displaystyle\bigvee_{u\in N(v)}W_r(u),&E(v)=1,\\
   \displaystyle\bigwedge_{u\in N(v)}W_r(u),&E(v)=0.
 \end{cases}
\]
A chosen move needs one winning successor; an opponent's move requires all
successors to be winning. Induction gives both this interpretation and
dependence of \(W_r(v)\) on \(\tau_v^{(r)}\).
\end{proof}

\paragraph{Why final labels matter.}
When the target is available only through observations or a black-box
procedure, its internal computation may be unknown or inaccessible. In
particular, the training data may contain the answer to a graph query without
any of the table entries that a particular dynamic program would use to
compute that answer. Our learner needs only rooted colored graphs and their
final binary labels: neither intermediate DP states nor type identifiers are
training targets. The proof requires that the target depend on the specified
finite-depth type and, for exact correctness on the whole support, that the
sample cover that support. It does not require the learner to recover a
particular DP implementation. Thus the result separates the availability of
sufficient local information from the availability of an execution trace.

\paragraph{Is the tower dependence necessary?}
For arbitrary type-level targets, a tower-scale width is unavoidable. Write \(\twr_1(x)=2^x\)
and \(\twr_{j+1}(x)=2^{\twr_j(x)}\).
\begin{theorem}[Informal worst-case width lower bound]
\label{thm:informal_tower_lower_bound}
For every \(k\ge3\) and \(L\ge2\), there is a binary function on
depth-\(L\) Max unfolding types such that any depth-\(L\) Max-GNN computing
it on every allowed \(k\)-colored graph has
\[
 d_{L-1}\ge\twr_{L-1}(k-2)+1.
\]
This holds for arbitrary shared layer maps, arbitrary real parameters, and
an arbitrary final predictor. At \(L=k-1\), the required tower height
is \(k-2\).
\end{theorem}
\Cref{app:tower} gives a direct proof: recursively chosen sets yield
tower-many distinguishable branch types, and their parity label makes each
branch essential to the last maximum. One coordinate can have only one
unique maximizer, forcing the width bound. The same construction gives a
constant-error lower bound in \Cref{app:cor:parity_distribution}.
This is a worst-case statement over type functions; it does not show that
colorful \(k\)-path itself requires tower width. Learning narrower
representations for structured targets is the question in
\Cref{sec:discussion}.

\subsection{Proof overview}
\label{subsec:proof_overview}
The proof is guided by a simple observation.   Whether a vertex \(v\) is the
endpoint of a colorful \(k\)-path is determined by its depth-\((k-1)\) Max
unfolding type \(\tau_v^{(k-1)}\).  Thus, we need to show that the GNN assigns distinguishable vectors to different Max unfolding types.  Once this is true, the final prediction problem reduces to a finite classification problem over types: some types are
\emph{good}, corresponding to roots that are endpoints of colorful \(k\)-paths, and the remaining types are \emph{bad}.

The main technical task is therefore to prove that the random Max-GNN acts as
a hash for Max unfolding types.  Suppose that, at some layer, different
types have already been assigned well-separated representation vectors.  The
next Max unfolding type is determined by the current type of the root
together with the set of types appearing among its neighbors.  This is exactly
the information processed by the concatenation and max-aggregation step of a
Max-GNN.  The difficulty is that the coordinate-wise max operation by itself
can collapse distinct subsets. A key to circumvent this is to observe that the object that max acts on is not arbitrary; it is the image of a random Gaussian map.  The
random Gaussian matrix before the max step prevents this collapse: after a
Gaussian projection, the subset-max vectors become separated with high
probability.

We prove a stronger statement than mere injectivity.  For the finite family of
vectors representing all possible types at a given layer, we track two
quantities: its \emph{radius} and its \emph{convex margin}.  The radius prevents the vectors
from blowing up, while the convex margin guarantees robust separation from the convex
hull of the other type vectors.  The single-layer analysis shows that if the
current family has bounded radius and positive convex margin, then after applying a
random Gaussian map, taking all subset-wise maxima, and concatenating the two
parts, the next family again has bounded radius and positive convex margin with high
probability.  Iterating this argument for \(k-1\) layers shows that all
depth-\((k-1)\) Max unfolding types receive distinct, and in fact
geometrically well-separated, vectors.

It remains to learn the final good-versus-bad labeling of these types from final labels only.  After the random Max-GNN layers, each supported type corresponds to a fixed vector.  A final scaled-bias random ReLU layer maps these separated type vectors to a feature space in which the supported type labels are linearly realizable with high probability.  Since the training sample contains each supported type at least once, training only the last linear readout by gradient descent on the logistic loss is a linearly separable logistic-regression problem.  Consequently, after sufficiently many iterations, the thresholded readout correctly separates the good types from the bad types, and hence correctly classifies every supported input type.

\subsection{Related Work}

\paragraph{Subgraph detection and counting.}
Chen et al.~\cite[Corollary~3.4]{chen2020can} prove that standard
message-passing GNNs cannot count arbitrary induced subgraphs, including
triangles. Pellizzoni et
al.~\cite[Theorems~2--3 and Corollary~1]{pellizzoni2025graph} obtain
positive counting results under an \((\ell,r)\)-identifiability condition
on the graph family: equal depth-\(\ell\) unfolding types must determine
isomorphic rooted radius-\(r\) neighborhoods. Their model size and
sample-complexity bounds depend on the number of unfolding types in
that family. They also give a dynamic program for tree embeddings with
specified color constraints, whose GNN realization assumes a bounded-degree
graph family~\cite[Theorems~4--5]{pellizzoni2025graph}.
Nerem et al.~\cite[Lemma~29]{nerem2026randomfeatures} explicitly construct
an MPNN of width \(\exp(O(k))\) that detects colorful copies of a rooted
\(k\)-vertex tree on a given coloring. This includes colorful \(k\)-path
endpoint detection. We show that this predicate can be learned from
final node labels using a frozen random Max-GNN and a trainable readout.
For fixed \(k\ge2\) and \(L\ge1\), our guarantee for binary functions of
depth-\(L\) Max types applies uniformly to
\emph{all finite \(k\)-colored graphs without isolated vertices},
with no identifiability assumption or bound on graph size or degree.

\paragraph{Final-label supervision and optimization.}
Dudzik and Veli\v{c}kovi\'{c}~\cite{dudzik2022dynamic} formalize the
algebraic correspondence between message passing and dynamic programming,
which explains how an architecture can represent the required updates.
The algorithmic-alignment learning theorem of Xu et
al.~\cite[Theorem~3.6(b)]{xu2020what} assumes sequential module training
with correct intermediate labels. Fetrat Qharabagh et
al.~\cite{qharabagh2026exact} prove exact graph-algorithm execution by
learning supervised local instruction templates under degree and
precision bounds. Our guarantee for binary Max-type functions uses only
final node labels, removing the need for intermediate DP labels or
instruction templates. Nerem et al.~\cite{nerem2026shortestpaths} show
that a min-aggregation GNN that minimizes a sparsity-regularized loss on
a small, carefully designed training set implements \(K\) Bellman--Ford
steps on graphs of arbitrary size. Wittig et
al.~\cite{wittig2026algorithms} also use final outputs and prove
generalization from suitable finite collections of small graphs to graphs
of arbitrary size. Both guarantees are conditional on achieving
sufficiently low regularized training loss. In our finite-color,
fixed-depth setting, we prove that, under the stated width bounds,
gradient descent on the final readout's logistic loss reaches zero
classification error in finitely many iterations with high probability.
If the sample covers every supported Max type, the resulting classifier
is correct on every input with a supported type, regardless of graph size
(\Cref{thm:gd_succeeds_minimal}).

\paragraph{Frozen random representations.}
Daniely et al.~\cite{daniely2016initialization} show that deep random
representations approximate functions in compositional kernel spaces
through a linear readout. Gallicchio and
Micheli~\cite{gallicchio2020fast} train linear readouts on frozen random
graph reservoirs and establish stability conditions for the recurrent
embeddings. For max aggregation, Xu et
al.~\cite[Corollary~9]{xu2019how} show that a suitable embedding
followed by max pooling distinguishes sets of neighbor features.
These results leave open whether random finite-width Max-GNN layers
preserve this information through repeated aggregation.
Coordinate-wise maxima can merge distinct sets even when their individual
vectors are distinct. We address this obstruction by proving that repeated
Gaussian maps and max aggregation preserve a quantitative separation
between all types. A final fixed random ReLU map then makes every binary
labeling of those types linearly realizable. Thus the same finite random
representation supports all such targets by training only the readout.

\subsection{Paper Organization.}
The rest of the paper is organized as follows.  \Cref{sec:preliminaries}
defines the colorful \(k\)-path endpoint task, the Max-GNN architecture, and
the final prediction rule.  \Cref{sec:types} introduces Max
neighborhood-unfolding types and proves that depth-\((k-1)\) types determine
the target label.
\Cref{sec:MAX-GNN} develops the geometric random-layer
analysis and proves separation of all Max unfolding types.  \Cref{sec:training_network}
then analyzes the final random ReLU feature map and proves the final-label
learning theorem. \Cref{sec:discussion} poses the problem of training
intermediate layers at smaller widths.
\Cref{app:tower} proves the unconditional tower width lower bound.

\section{Preliminaries}
\label{sec:preliminaries}

We write $[k]:=\{1,\ldots,k\}$. Unless a base is specified,
$\log$ denotes the natural logarithm. For vectors
$x\in\mathbb R^d$ and $y\in\mathbb R^{d'}$, we write
\[
        x\circ y\in\mathbb R^{d+d'}
\]
for their concatenation.
For a matrix \(M\), we write \(M_{i,*}\) for its \(i\)-th row and
\(M_{*,j}\) for its \(j\)-th column; rows and columns are identified with
Euclidean vectors when used in inner products. All graphs are finite, simple, and have no isolated
vertices.  For a vertex $v$, let $N(v)$ denote its nonempty set of neighbors.
The maximum of a finite nonempty set of vectors is always taken
coordinate-wise.

\paragraph{Colorful $k$-path endpoint detection.}
Let $G=(V,E)$ be a graph equipped with a coloring
\[
        c:V\to[k].
\]
A path on $k$ vertices is an ordered sequence
\[
        P=v_1v_2\cdots v_k
\]
of distinct vertices such that $v_iv_{i+1}\in E$ for every
$i=1,\ldots,k-1$.  The path is \emph{colorful} if
\[
        \{c(v_1),\ldots,c(v_k)\}=[k].
\]
The colorful $k$-path endpoint function on rooted colored graphs is
\[
        f_k(G,c,v)
        :=
        \mathbf 1
        \left[
        \text{there exists a colorful } k\text{-path } v_1\cdots v_k
        \text{ with } v_k=v
        \right].
\]

\paragraph{Max-GNN layers.}
We consider message-passing architectures whose aggregation operation is the
coordinate-wise maximum.  Each vertex is initialized by an embedding of its
color.  Let
\[
        E_{\mathrm{emb}}\in\mathbb R^{d\times k}
\]
be the color-embedding matrix, with i.i.d.\ standard Gaussian entries.  The initial representation of a vertex
$v\in V$ is
\[
        \mathbf x_v^{(0)}
        :=
        E_{\mathrm{emb}}e_{c(v)},
\]
where $e_{c(v)}$ is the corresponding standard basis vector in
$\mathbb R^k$.

In general, for $i=1,\ldots,t$, a message-passing GNN updates node representations by
\begin{equation}\label{eq:gnn_general}
    \mathbf{x}_v^{(i)}
    :=
    f^{(i)}
    \left(
        \mathbf{x}_v^{(i-1)},
        \operatorname{AGG}^{(i)}
        \left(
           \{\!\!\{ \mathbf{x}_u^{(i-1)} : u \in N(v) \}\!\!\}
        \right)
    \right),
\end{equation}
where $f^{(i)}$ is a feedforward neural network and
$\operatorname{AGG}^{(i)}$ is a permutation-invariant aggregation function.
In this paper, we use the following Max-GNN update rule:
\[
        \mathbf x_v^{(r)}
        :=
        W^{(r)}
        \left(
        \mathbf x_v^{(r-1)}
        \circ
        \max_{u\in N(v)}\mathbf x_u^{(r-1)}
        \right),
        \qquad
        W^{(r)}\in\mathbb R^{d\times 2d}.
\]

\paragraph{Final random-feature layer and prediction rule.}
Fix an arbitrary message-passing depth \(L\ge1\).  After the first \(L-1\)
random Max-GNN layers, define the depth-\(L\) pre-activation feature
\[
        \mathbf h_v^{(L)}
        :=
        \mathbf x_v^{(L-1)}
        \circ
        \max_{u\in N(v)}\mathbf x_u^{(L-1)}
        \in\mathbb R^{2d}.
\]
A fixed random affine-ReLU layer maps \(\mathbf h_v^{(L)}\) to a feature
vector \(\mathbf z_v\in\mathbb R^q\), and only the final linear readout
\(\beta\in\mathbb R^q\) is trained.  The precise scaled-bias construction is
given in \Cref{subsec:learning_layer_setup}.

The induced binary prediction is
\[
        \widehat f_\beta(G,c,v)
        :=
        \mathbf 1\{\langle\beta,\mathbf z_v\rangle>0\}.
\]
For the colorful \(k\)-path endpoint task, we take \(L=k-1\) and compare this
prediction with \(f_k(G,c,v)\).

\begin{figure}[htbp]
\centering
\includegraphics[width=\linewidth]{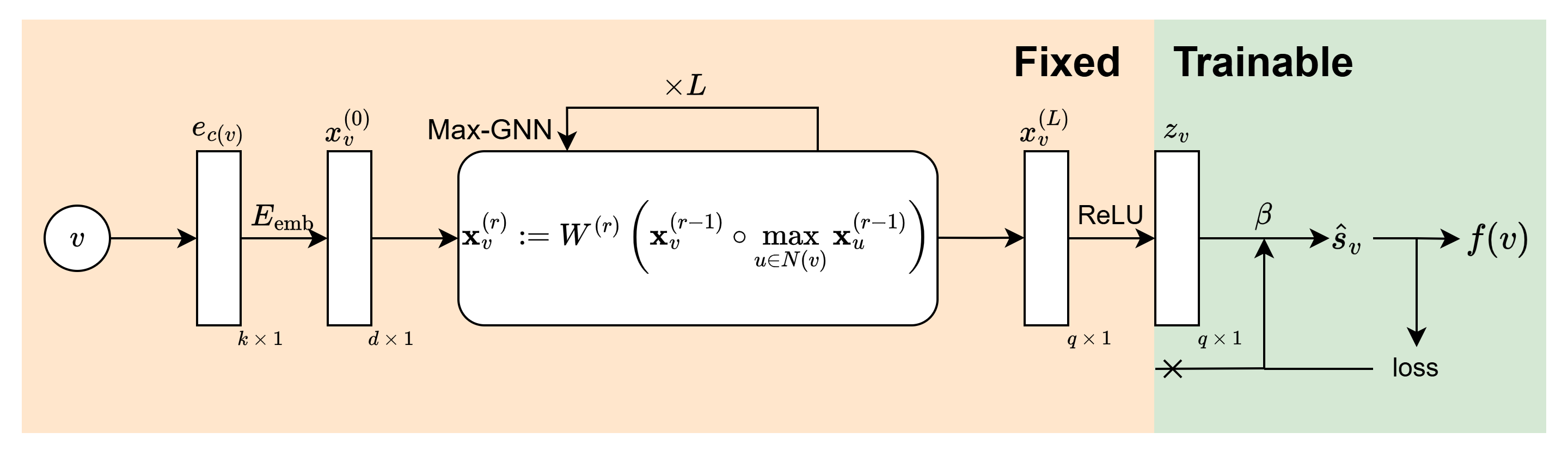}
\caption{The architecture analyzed in the learning theorem. There are
\(L\) neighbor-aggregation steps: \(L-1\) linear Max-GNN updates and
the final aggregation in \(\mathbf h_v^{(L)}\). The independent
affine-ReLU map has width \(q\). For colorful \(k\)-path, \(L=k-1\).}
\label{fig:architecture}
\end{figure}

\Cref{fig:architecture} shows the architecture.

\section{Max Neighborhood-Unfolding Types}
\label{sec:types}

\begin{definition}[Max neighborhood-unfolding types]
Fix \(k\ge 1\).  The depth-\(r\) objects
\(\mathcal T_{r,k}\) are defined recursively by
\[
        \mathcal T_{0,k}:=[k],
\]
and, for \(r\ge 1\),
\[
        \mathcal T_{r,k}
        :=
        \mathcal T_{r-1,k}
        \times
        \left(2^{\mathcal T_{r-1,k}}\setminus\{\emptyset\}\right).
\]
We call these objects \emph{Max neighborhood-unfolding types}, or simply \emph{Max unfolding types} when no confusion can arise.
Thus a depth-\(r\) type is a pair \(\tau=(\sigma,S)\), where
\(\sigma\in\mathcal T_{r-1,k}\) is the previous type of the root and
\(\emptyset\neq S\subseteq\mathcal T_{r-1,k}\) is the set of previous-layer
types appearing among its neighbors.

Given a colored graph \((G,c)\) and a vertex \(v\in V(G)\), define
\[
        \tau_v^{(0)}:=c(v),
\]
and, for \(r\ge 1\),
\[
        \tau_v^{(r)}
        :=
        \left(
        \tau_v^{(r-1)},
        \{\tau_u^{(r-1)}:u\in N(v)\}
        \right).
\]
\end{definition}

\paragraph{Type-count upper-bound sequence.}
The recursively defined family also contains formal types that need not
occur in any graph. Our random representation separates this full family;
the supported or graph-realizable subset can be much smaller.
For fixed \(k\ge1\), define
\begin{equation}    \label{eq:def_N}
        N_0:=k,
        \qquad
        N_{r+1}:=N_r2^{N_r}.
\end{equation}
This deterministic sequence upper bounds the number of depth-\(r\)
types and will be used throughout the paper.

By a simple direct induction, one can show the following.

\begin{fact}[Type-count upper bound]
\label{fact:type_count_upper_bound}
Let \(N_0=k\) and \(N_{r+1}=N_r2^{N_r}\) be the deterministic size sequence
defined above. Then
\[
        |\mathcal T_{r,k}|\le N_r
        \qquad
        \text{for every } r\ge0.
\]
\end{fact}

\begin{proof}
The claim follows by induction.  For \(r=0\),
\[
        |\mathcal T_{0,k}|=k=N_0.
\]
If \(|\mathcal T_{r,k}|\le N_r\), then
\[
\begin{aligned}
        |\mathcal T_{r+1,k}|
        &=
        |\mathcal T_{r,k}|
        \left(2^{|\mathcal T_{r,k}|}-1\right)  \\
        &\le
        |\mathcal T_{r,k}|2^{|\mathcal T_{r,k}|} \\
        &\le
        N_r2^{N_r}
        =
        N_{r+1}.
\end{aligned}
\]
\end{proof}

\begin{definition}[Type-level pre-activation vectors]
\label{def:type_vectors}
Fix the parameters
\[
        E_{\mathrm{emb}},W^{(1)},W^{(2)},\ldots
\]
of a Max-GNN.  For
\(a\in[k]\), set
\[
    \mathbf x_a^{(0)}:=E_{\mathrm{emb}}e_a.
\]
Recursively, for $r \ge 1$, for
\(\tau=(\sigma,S)\in\mathcal T_{r,k}\), set
\[
        \mathbf x_\tau^{(r)}
        :=
        W^{(r)}
        \left(
        \mathbf x_\sigma^{(r-1)}
        \circ
        \max_{\zeta \in S}\mathbf x_\zeta^{(r-1)}
        \right),
\]
and define the associated type-level pre-activation vector by
\[
        \mathbf h_\tau^{(r)}
        :=
        \mathbf x_\sigma^{(r-1)}
        \circ
        \max_{\zeta \in S}\mathbf x_\zeta^{(r-1)}.
\]

\end{definition}

Given \Cref{def:type_vectors}, using induction we can prove the following lemma, which states that the Max-GNN representation of a vertex is determined by its Max unfolding type.

\begin{lemma}
\label{lem:maxgnn_representation_determined_by_type}
Fix the parameters
\[
        E_{\mathrm{emb}},W^{(1)},\ldots,W^{(t)}
\]
of a Max-GNN.  For every \(r=0,\ldots,t\), every colored graph \((G,c)\),
and every vertex \(v\in V(G)\), the type-level vectors from
\Cref{def:type_vectors} satisfy
\[
        \mathbf x_v^{(r)}=\mathbf x_{\tau_v^{(r)}}^{(r)}.
\]
In particular, if \(\tau_u^{(r)}=\tau_v^{(r)}\), then
\[
        \mathbf x_u^{(r)}=\mathbf x_v^{(r)}.
\]
\end{lemma}

\begin{proof}
We prove it by induction. The case \(r=0\) is the definition of the color embedding.  For
\(r\ge1\), if \(\tau_v^{(r)}=(\sigma,S)\), then
\(\sigma=\tau_v^{(r-1)}\) and
\(S=\{\tau_u^{(r-1)}:u\in N(v)\}\).  By the induction hypothesis, the
neighbor representations are exactly
\(\{\mathbf x_\zeta^{(r-1)}:\zeta\in S\}\), up to multiplicity.  Since coordinate-wise
maximum ignores multiplicities, the Max-GNN update gives precisely the
recursive formula above.
\end{proof}

\begin{definition}[Root color and supported color sequences]
For a type \(\tau\in\mathcal T_{r,k}\), define its root color
\(\operatorname{col}(\tau)\in[k]\) recursively by
\[
        \operatorname{col}(a):=a
        \qquad\text{for }a\in[k],
\]
and
\[
        \operatorname{col}((\sigma,S)):=\operatorname{col}(\sigma).
\]

We also define a set \(\mathsf{Seq}(\tau)\) of color-simple root-ending color
sequences.  If \(\tau=a\in[k]\), then
\[
        \mathsf{Seq}(\tau):=\{(a)\}.
\]
If \(\tau=(\sigma,S)\in\mathcal T_{r,k}\) with \(r\ge1\), let \(a:=\operatorname{col}(\tau)\).  Then
\[
        \mathsf{Seq}(\tau)
        :=
        \{(a)\}
        \cup
        \left\{
        (a_0,\ldots,a_t,a)
        :
        \zeta\in S,\,
        (a_0,\ldots,a_t)\in\mathsf{Seq}(\zeta),\,
        a\notin\{a_0,\ldots,a_t\}
        \right\}.
\]
\end{definition}

The following shows that the colorful simple paths ending at $v$ are determined by the Max unfolding type of $v$.
\begin{lemma}
\label{lem:color_simple_path_determined_by_tree}
Let \((G,c)\) be a graph colored by \([k]\).  For every vertex \(v\in V(G)\),
every depth \(r\ge0\), and every sequence of distinct colors
\[
        (a_0,\ldots,a_t),
        \qquad t\le r,
\]
the following are equivalent:
\begin{enumerate}
    \item \(G\) contains a path \(v_0v_1\cdots v_t\) such that
    \(v_t=v\) and \(c(v_j)=a_j\) for every \(j=0,\ldots,t\).
    \item \((a_0,\ldots,a_t)\in\mathsf{Seq}(\tau_v^{(r)})\).
\end{enumerate}
\end{lemma}

\begin{proof}
We prove the equivalence by induction on \(r\).  For \(r=0\), we have
\(t=0\), and both statements say exactly that \(c(v)=a_0\).

Assume \(r\ge1\) and write
\[
        \tau_v^{(r)}
        =
        \left(\tau_v^{(r-1)},S_v\right),
        \qquad
        S_v:=\{\tau_u^{(r-1)}:u\in N(v)\}.
\]
If a path \(v_0\cdots v_t\) ending at \(v\) exists, the case \(t=0\) gives
the trivial sequence \((c(v))\).  If \(t\ge1\), then the prefix
\(v_0\cdots v_{t-1}\) ends at a neighbor \(u\in N(v)\).  By induction,
\((a_0,\ldots,a_{t-1})\in\mathsf{Seq}(\tau_u^{(r-1)})\), and
\(\tau_u^{(r-1)}\in S_v\).  Since the colors are distinct, the recursive
definition of \(\mathsf{Seq}\) allows appending \(a_t=c(v)\).

Conversely, if \((a_0,\ldots,a_t)\in\mathsf{Seq}(\tau_v^{(r)})\), then either
\(t=0\), in which case the trivial path at \(v\) suffices, or the recursive
definition gives a type \(\zeta \in S_v\) such that
\[
        (a_0,\ldots,a_{t-1})\in\mathsf{Seq}(\zeta)
        \quad\text{and}\quad
        a_t=c(v).
\]
Choose \(u\in N(v)\) with \(\tau_u^{(r-1)}=\zeta\).  By induction, there is a
path ending at \(u\) with color sequence \((a_0,\ldots,a_{t-1})\).  Appending
the edge \(uv\) gives the desired path ending at \(v\).  The colors are
distinct, so \(v\) did not already occur in the prefix.
\end{proof}

The following lemma shows that whether there is a colorful $k$-path ending at $v$ is determined by depth-\((k-1)\) Max unfolding type of $v$.
\begin{lemma}
\label{lem:colorful_path_determined_by_tree}
Let \((G,c)\) be a graph colored by \([k]\), with \(k\ge1\).  A vertex \(v\)
is the endpoint of a colorful \(k\)-path in \(G\) if and only if there exists
a permutation \((a_1,\ldots,a_k)\) of \([k]\) such that
\[
        (a_1,\ldots,a_k)
        \in
        \mathsf{Seq}(\tau_v^{(k-1)}).
\]
\end{lemma}

\begin{proof}
A colorful \(k\)-path is exactly a path on \(k\) vertices whose color sequence
is a permutation of \([k]\).  Its length is \(k-1\), so the claim follows from
\Cref{lem:color_simple_path_determined_by_tree} with \(r=k-1\).
\end{proof}

\section{Random Max-GNN} \label{sec:MAX-GNN}

In this section, we study in detail how our Max-GNN transforms the representation from layer to layer. We first focus on a single layer, showing that as long as the representation vectors of this layer have an upper bounded radius and a lower bounded convex margin, the representation vectors of the next layer also enjoy these properties, and the probability of failure is explicitly controlled. This allows us to understand the behavior of full layers.

\subsection{Geometry of Representation Families}
\label{sec:setup}

We first define the geometric quantities that will be tracked under the operations appearing in the Max-GNN.

\begin{definition}
Let $\Fcal$ be a finite family of at least two labelled points in
$\mathbb{R}^n$, not necessarily all distinct. Deleting a point from a
family means deleting just its labelled occurrence. We define the following parameters associated with $\Fcal$:
\begin{itemize}
    \item \textbf{Radius:} $\rho(\Fcal) := \max_{v \in \Fcal} \|v\|_2$.

    \item \textbf{Convex Margin:} $\delta(\Fcal) := \min_{v \in \Fcal} \min_{y \in \operatorname{conv}(\Fcal \setminus \{v\})} \|v - y\|_2$, where $\operatorname{conv}$ denotes the convex hull.
\end{itemize}
\end{definition}

The radius is the radius of the smallest Euclidean ball centered at the origin that contains $\Fcal$. The convex margin represents the minimum Euclidean distance from any point of $\Fcal$ to the convex hull of the remaining points. A simple fact is:

\begin{fact}    \label{fact:distinct_pts}
    If $\Fcal$ contains identical points, then $\delta(\Fcal) = 0$.
\end{fact}

Define the subset-max family
\begin{equation}    \label{eq:def_F_max}
    \Fcal^{\max} := \{ \max(A) \mid A \subseteq \Fcal, A \neq \emptyset \} \subseteq \mathbb{R}^n,
\end{equation}
where the $\max$ is taken coordinate-wise. The family $\Fcal^{\max}$ is also treated as a \emph{family} of points, in other words, a multiset. Note that even if points in $\Fcal$ are all distinct, $\Fcal^{\max}$ might still become a multiset. For example, if $\Fcal = \{(1,1,0), (1,0,1), (0,1,1)\}$, then,
\begin{equation}    \label{eq:f_max_0_convex_margin}
    \Fcal^{\max} = \{(1,1,0), (1,0,1), (0,1,1), (1,1,1), (1,1,1), (1,1,1), (1,1,1)\}.
\end{equation}
This small example demonstrates that, while $\delta(\Fcal) > 0$, one can have $\delta(\Fcal^{\max}) = 0$.

Our main goal in this section is to show that, starting from a family $\Fcal$ that corresponds to the representation in layer $i$ in our GNN, if $\Fcal$ has bounded radius and convex margin, then our GNN architecture ensures that, with high probability, the representation in the next layer still has bounded radius and convex margin, which in particular guarantees that all points are distinct by \Cref{fact:distinct_pts}.

Since $\Fcal \subseteq \Fcal^{\max}$, we have the following useful fact.

\begin{fact}    \label{fact:subset}
     $\rho(\Fcal) \le \rho(\Fcal^{\max})$, $\delta(\Fcal) \ge \delta(\Fcal^{\max})$.
\end{fact}

\begin{remark}  \label{rmk:study_object}
    This naive property allows us to focus on $\Fcal^{\max}$. Technically, we only need to show $\delta(\Fcal^{\max}) > 0$, which by \Cref{fact:subset} automatically implies $\delta(\Fcal) > 0$, and by our later analysis will also imply $\delta(\Fcal \times\Fcal^{\max}) >0$, where $\Fcal \times\Fcal^{\max}$ denotes the family of representations of Max unfolding types. In other words, this allows us to focus on $\Fcal^{\max}$ instead of on $\Fcal \times\Fcal^{\max}$. One might also ask whether $\Fcal$ is the more basic object of study. Later, we will exhibit a difficulty of working with $\Fcal$ directly, and why working with $\Fcal^{\max}$ instead can avoid that difficulty.
\end{remark}

Lastly, we prove the following equivalent formulation of the convex margin.

Here and below, if a family is a multiset, then
$\Fcal\setminus\{v\}$ means deleting the corresponding occurrence of $v$.

\begin{lemma}[Equivalence for positive convex margins]
\label{lem:convex_margin_equivalence}
Let $\Fcal$ be a finite family in $\mathbb{R}^n$ with $|\Fcal|\ge 2$, and let
$\gamma>0$. Then $\delta(\Fcal)\ge \gamma$ if and only if for every
$v\in\Fcal$ there exists a unit vector $u_v\in\mathbb{R}^n$ such that
\begin{equation}
\label{eq:geom_convex_margin_inp}
    \inp{u_v}{v-v'}\ge \gamma,
    \qquad \forall\, v'\in \Fcal\setminus\{v\}.
\end{equation}
Moreover, if $\delta(\Fcal)>0$, then $u_v$ may be chosen in
$\operatorname{span}(\Fcal)$.
\end{lemma}

\begin{proof}
$(\implies)$ Fix $v\in\Fcal$ and let
$C_v=\operatorname{conv}(\Fcal\setminus\{v\})$. Since $|\Fcal|\ge2$, the set
$C_v$ is non-empty, compact, and convex. Let $y^*$ be the Euclidean projection
of $v$ onto $C_v$. Since $\delta(\Fcal)\ge\gamma>0$, we have
$\|v-y^*\|_2\ge\gamma$, and hence $v\ne y^*$. Define
\[
    u_v := \frac{v-y^*}{\|v-y^*\|_2}.
\]
By the projection theorem, for every $y\in C_v$,
\[
    \inp{v-y^*}{y-y^*}\le 0.
\]
In particular, for every $v'\in\Fcal\setminus\{v\}$,
\begin{align*}
    \inp{v-y^*}{v-v'}
    &= \|v-y^*\|_2^2 + \inp{v-y^*}{y^*-v'} \\
    &= \|v-y^*\|_2^2 - \inp{v-y^*}{v'-y^*}
    \ge \|v-y^*\|_2^2.
\end{align*}
Dividing by $\|v-y^*\|_2$ gives
\[
    \inp{u_v}{v-v'}\ge \|v-y^*\|_2\ge \gamma.
\]
Since $y^*\in\operatorname{conv}(\Fcal\setminus\{v\})$, we also have
$u_v\in\operatorname{span}(\Fcal)$.

$(\impliedby)$ Suppose that for every $v\in\Fcal$ there is a unit vector
$u_v$ satisfying \eqref{eq:geom_convex_margin_inp}. Fix $v\in\Fcal$ and any
$y\in C_v$. Write
$y=\sum_{v'\ne v}\lambda_{v'}v'$, where $\lambda_{v'}\ge0$ and
$\sum_{v'\ne v}\lambda_{v'}=1$. Then
\[
    \inp{u_v}{v-y}
    =\sum_{v'\ne v}\lambda_{v'}\inp{u_v}{v-v'}
    \ge \gamma.
\]
By Cauchy--Schwarz,
\[
    \|v-y\|_2\ge \inp{u_v}{v-y}\ge \gamma.
\]
Taking the minimum over $y\in C_v$ and then over $v\in\Fcal$ gives
$\delta(\Fcal)\ge\gamma$.
\end{proof}

We will frequently use \eqref{eq:geom_convex_margin_inp}. An advantage is that it allows us to work with only \emph{finitely} many points, i.e., points $v' \in \Fcal \setminus \{v\}$, instead of infinitely many points in $\operatorname{conv}(\Fcal \setminus \{v\})$.

In the rest of the section, we will study in detail how the radius and convex margin change under the transformations in our GNN, i.e., the concatenation, the max, and the random Gaussian matrix.

\subsection{Technical Tools}
\label{sec:probability}

First, we recall Lipschitz continuity and its basic properties.

\begin{definition}[Lipschitz continuity]
A function $f: \mathbb{R}^n \to \mathbb{R}$ is $L$-Lipschitz with respect to the Euclidean norm if for all $x, y \in \mathbb{R}^n$,
\[
    |f(x) - f(y)| \le L \|x - y\|_2.
\]
\end{definition}

\begin{fact}[Properties of Lipschitz]
\label{fact:lipschitz_props}
\begin{enumerate}
    \item If $f_i$ is $L$-Lipschitz for $i \in [t]$, then every $f \in \convex(f_i: i \in [t])$ is $L$-Lipschitz.

    \item If $f$ is $L_1$-Lipschitz and $g$ is $L_2$-Lipschitz, then $h(x) = |f(x) - g(x)|$ is $(L_1 + L_2)$-Lipschitz.
\end{enumerate}
\end{fact}

Next, we need properties of sub-Gaussian and sub-exponential variables.

\begin{definition}[Sub-gaussian, sub-exponential, Orlicz Norms]
A random variable $X$ is sub-gaussian if its $\psi_2$-norm is finite:
\[
    \|X\|_{\psi_2} := \inf \{ t > 0 : \Ex{\exp(X^2 / t^2)} \le 2 \}.
\]
This implies the tail bound: $\Prob{|X| \ge t} \le 2 \exp(-ct^2 / \|X\|_{\psi_2}^2)$ for an absolute constant $c > 0$.

A random variable $X$ is sub-exponential if its $\psi_1$-norm is finite:
\[
    \|X\|_{\psi_1} := \inf \{ t > 0 : \Ex{\exp(|X| / t)} \le 2 \}.
\]
This implies the tail bound: $\Prob{|X| \ge t} \le 2 \exp(-c t / \|X\|_{\psi_1})$ for an absolute constant $c > 0$.
\end{definition}

Applying the inequality $e^x \ge 1+x$ to the definitions of the $\psi_i$-norms, we get

\begin{fact}[Expectation Bounded by Orlicz Norms]
\label{fact:orlicz_expectation}
For any random variable $X$, we have
    $\Ex{X} \le \Ex{|X|} \le \min\left(\|X\|_{\psi_1}, \|X\|_{\psi_2}\right)$.
\end{fact}

\begin{fact}[Centering and Orlicz Norms]
\label{fact:centering_orlicz}
Let $X$ be a random variable.
\begin{itemize}
    \item If $X$ is sub-Gaussian, then $X - \mathbb{E}[X]$ is sub-Gaussian and
        $\|X - \mathbb{E}[X]\|_{\psi_2} \le 2\|X\|_{\psi_2}$.
    \item If $X$ is sub-exponential, then $X - \mathbb{E}[X]$ is sub-exponential and
        $\|X - \mathbb{E}[X]\|_{\psi_1} \le 2\|X\|_{\psi_1}$.
\end{itemize}
\end{fact}

A fundamental fact for us is the following property of a Lipschitz function on Gaussian random variables.

\begin{fact}[Lipschitz implies sub-Gaussian]
\label{fact:gaussian_lipschitz_subgaussian}
Let $w \sim \Gauss(0, \sigma^2 I_n)$ be a Gaussian vector, and let $f: \mathbb{R}^n \to \mathbb{R}$ be $L$-Lipschitz. Then the random variable $f(w) - \Ex{f(w)}$ is sub-gaussian. Specifically, there exists an absolute constant $c > 0$ such that
    $\|f(w) - \Ex{f(w)}\|_{\psi_2} \le c L \sigma$.
\end{fact}

\begin{fact}[Product of Sub-gaussians is Sub-exponential]
\label{fact:subgaussian_product}
Let $X$ and $Y$ be sub-gaussian random variables (not necessarily independent). Then their product $XY$ is a sub-exponential random variable, and
\[
    \|XY\|_{\psi_1} \le \|X\|_{\psi_2} \|Y\|_{\psi_2}.
\]
\end{fact}

We use the following standard Bernstein inequality for sums of independent
sub-exponential random variables; see, e.g.,
\cite[Theorem~2.9.1]{Vershynin_2026}.

\begin{fact}[Bernstein's Inequality for Sub-exponential Variables]
\label{fact:bernstein_subexp}
Let $X_1, \dots, X_t$ be independent sub-exponential random variables. Let $\max_{1 \le i \le t} \|X_i\|_{\psi_1} \le K$. Then, there exists an absolute constant $c > 0$ such that for every $a \ge 0$,
\[
    \Prob{ \left| \sum_{i=1}^t X_i - \sum_{i=1}^t \Ex{X_i} \right| \ge a } \le 2 \exp \left( -c \min \left( \frac{a^2}{t K^2}, \frac{a}{K} \right) \right).
\]
\end{fact}

\begin{fact}
\label{fact:gaussian_max}
    Let $X_1, \dots, X_t$ be a finite collection of Gaussian random variables, not necessarily independent, satisfying $\Ex{X_i} = 0$ and $\Ex{X_i^2} \le \sigma^2$ for all $i$. Let
        $M = \max_{1 \le i \le t} X_i$.
    Then,
    \[
        \Ex{M} \le \sigma \sqrt{2 \log t} = O(\sigma \sqrt{\log t}).
    \]
\end{fact}

We need the following lower bound for Gaussian measure on a shifted small-ball.

\begin{fact}[Shifted Small-Ball Probability]
\label{fact:gaussian_small_ball_shifted}
    Let $Z \sim \Gauss(0, I_k)$. Let $u \in \mathbb{R}^k$ be a fixed vector with $\|u\|_2 \le 1$, and let $a \in (0, 1]$. There exists an absolute constant $c > 0$ such that
    \[
        \Prob{\|Z - u\|_2 \le a} \ge \left( \frac{c a}{\sqrt{k}} \right)^k.
    \]
\end{fact}

Finally, we need a property about convex sets in Hilbert spaces; see Brezis~\cite[Theorem~5.2]{brezis2011functional}.

\begin{fact}[Projection Theorem for Closed Convex Sets]
\label{fact:projection_theorem}
Let $C \subset \Hcal$ be a non-empty, closed, and convex set in a Hilbert space $\Hcal$ (such as $\mathbb{R}^n$ or $L^2(\Gauss)$), and let $x \in \Hcal$. There exists a unique point $y^* \in C$ that minimizes the distance to $x$, such that $\|x - y^*\|_\Hcal = \min_{y \in C} \|x - y\|_\Hcal$. Furthermore,
    $\inp{x - y^*}{y - y^*}_\Hcal \le 0$ for all $y \in C$.
\end{fact}

\subsection{Concatenation}\label{sec:concat}

Mathematically, the family of all possible concatenations of vectors from two families $\Fcal_1 \subset \mathbb{R}^{n_1}$ and $\Fcal_2 \subset \mathbb{R}^{n_2}$ is exactly their Cartesian product $\Fcal_1 \times \Fcal_2 \subset \mathbb{R}^{n_1 + n_2}$.

\begin{proposition}
\label{prop:concat_param}
Let $\Fcal_i\subset\mathbb{R}^{n_i}$, $i=1,2$, be finite families with
$|\Fcal_i|\ge2$ and $\delta(\Fcal_i)>0$. Then
\begin{enumerate}
    \item \textbf{Radius:}
    \[
        \rho(\Fcal_1\times\Fcal_2)
        \le \sqrt{\rho(\Fcal_1)^2+\rho(\Fcal_2)^2}.
    \]
    \item \textbf{Convex Margin:}
    \[
        \delta(\Fcal_1\times\Fcal_2)
        \ge
        \frac{\delta(\Fcal_1)\delta(\Fcal_2)}
        {\sqrt{\delta(\Fcal_1)^2+\delta(\Fcal_2)^2}}.
    \]
    Equivalently,
    \[
        \frac{1}{\delta(\Fcal_1\times\Fcal_2)^2}
        \le
        \frac{1}{\delta(\Fcal_1)^2}
        +
        \frac{1}{\delta(\Fcal_2)^2}.
    \]
\end{enumerate}
\end{proposition}

\begin{proof}
The radius bound is immediate: for $z=(x,y)\in\Fcal_1\times\Fcal_2$,
\[
    \|z\|_2^2=\|x\|_2^2+\|y\|_2^2
    \le \rho(\Fcal_1)^2+\rho(\Fcal_2)^2.
\]

For the convex margin bound, fix $z=(x,y)\in\Fcal_1\times\Fcal_2$ and
$w=(u,v)\in\operatorname{conv}(\Fcal_1\times\Fcal_2\setminus\{z\})$.
Write
\[
    w=\sum_{(x',y')\ne(x,y)}\lambda_{x',y'}(x',y'),
    \qquad
    \lambda_{x',y'}\ge0,
    \qquad
    \sum_{(x',y')\ne(x,y)}\lambda_{x',y'}=1.
\]
Define
\[
    p_1=\sum_{y'\ne y}\lambda_{x,y'},
    \qquad
    p_2=\sum_{x'\ne x}\lambda_{x',y},
    \qquad
    p_3=\sum_{x'\ne x,\,y'\ne y}\lambda_{x',y'}.
\]
Then $p_1,p_2,p_3\ge0$ and $p_1+p_2+p_3=1$. If $1-p_1>0$, define
\[
    \tilde u
    =\frac{1}{1-p_1}\sum_{x'\ne x}\left(\sum_{y'}\lambda_{x',y'}\right)x'
    \in\operatorname{conv}(\Fcal_1\setminus\{x\});
\]
if $1-p_1=0$, choose any
$\tilde u\in\operatorname{conv}(\Fcal_1\setminus\{x\})$. In both cases
$u=p_1x+(1-p_1)\tilde u$. Similarly, choose
$\tilde v\in\operatorname{conv}(\Fcal_2\setminus\{y\})$ so that
$v=p_2y+(1-p_2)\tilde v$. Therefore
\begin{align*}
    \|z-w\|_2^2
    &=\|x-u\|_2^2+\|y-v\|_2^2 \\
    &=(1-p_1)^2\|x-\tilde u\|_2^2
      +(1-p_2)^2\|y-\tilde v\|_2^2 \\
    &\ge (1-p_1)^2\delta(\Fcal_1)^2
      +(1-p_2)^2\delta(\Fcal_2)^2.
\end{align*}
Let $X=1-p_1$ and $Y=1-p_2$. Then $X,Y\in[0,1]$ and
$X+Y=1+p_3\ge1$. Since the lower bound is increasing in each coordinate
for $X,Y\ge0$, its minimum under $X+Y\ge1$ occurs on $X+Y=1$. Hence
\[
    X^2\delta(\Fcal_1)^2+Y^2\delta(\Fcal_2)^2
    \ge
    \frac{\delta(\Fcal_1)^2\delta(\Fcal_2)^2}
    {\delta(\Fcal_1)^2+\delta(\Fcal_2)^2}.
\]
Taking the infimum over $z$ and $w$ gives the claimed convex margin bound.
\end{proof}

We will use the following consequence.

\begin{corollary}   \label{cor:concate}
Let $\Fcal_i\subset\mathbb{R}^{n_i}$, $i=1,2$, be finite families with
$|\Fcal_i|\ge2$ and $\delta(\Fcal_i)>0$. If
$\rho(\Fcal_1),\rho(\Fcal_2)\le\rho$ and
$\delta(\Fcal_1),\delta(\Fcal_2)\ge\delta$, then
\[
    \rho(\Fcal_1\times\Fcal_2)\le \sqrt2\rho,
    \qquad
    \delta(\Fcal_1\times\Fcal_2)\ge \frac{\delta}{\sqrt2}.
\]
\end{corollary}

\subsection{Max composes with Gaussian}
\label{sec:max_Gaussian}

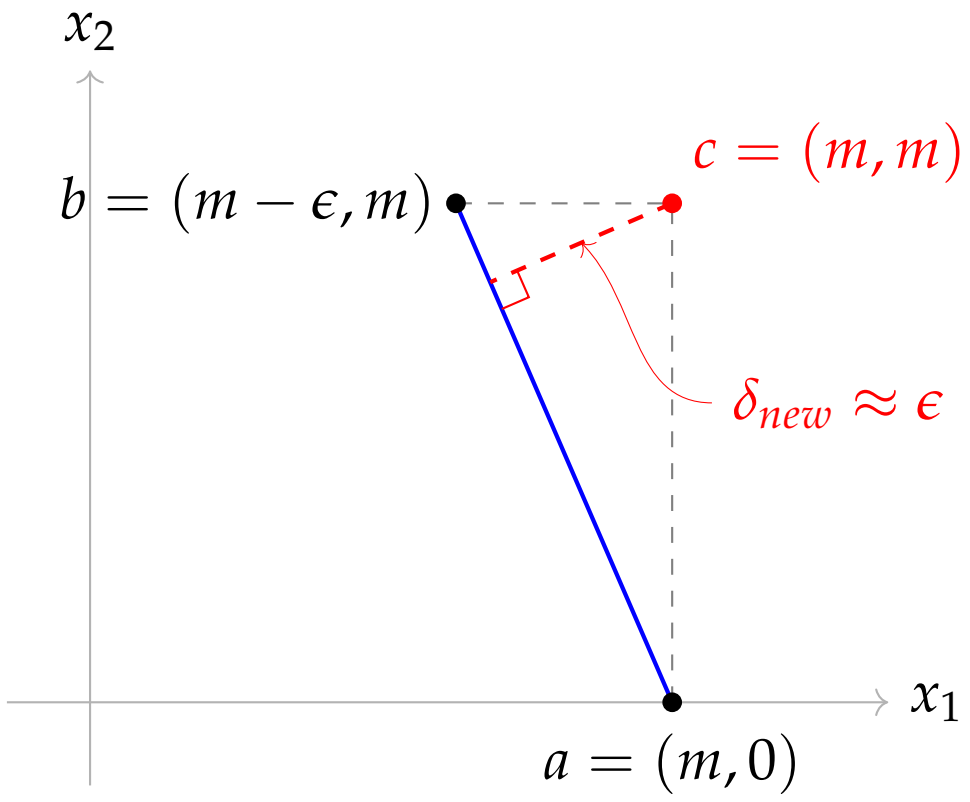
\begin{figure}[ht]
\centering
\begin{minipage}{0.48\textwidth}
    \centering
    \begin{tikzpicture}[scale=1.1]

        \draw[->, gray!60] (-0.5, 0) -- (4.8, 0) node[right, text=black] {$x_1$};
        \draw[->, gray!60] (0, -0.5) -- (0, 3.8) node[above, text=black] {$x_2$};

        \coordinate (A) at (3.5, 0);
        \coordinate (B) at (2.2, 3);
        \coordinate (C) at (3.5, 3);

        \draw[thick, blue] (A) -- (B);

        \coordinate (P) at ($(A)!(C)!(B)$);

        \draw[dashed, red, thick] (C) -- (P);
        \draw[dashed, gray] (B) -- (3.5, 3);
        \draw[dashed, gray] (A) -- (3.5, 3);

        \coordinate (dirC) at ($(P)!5pt!(C)$);
        \coordinate (dirA) at ($(P)!5pt!(A)$);
        \coordinate (corner) at ($(dirC)+(dirA)-(P)$);
        \draw[red, thin] (dirC) -- (corner) -- (dirA);

        \node[red, align=left] (deltaLabel) at (4.5, 1.8) {$\delta_{new} \approx \epsilon$};
        \draw[->, red, very thin] (deltaLabel) to[out=180, in=-45] ($(C)!0.5!(P)$);

        \filldraw[black] (A) circle (1.5pt) node[below, yshift=-2pt] {$a = (m,0)$};
        \filldraw[black] (B) circle (1.5pt) node[left] {$b = (m-\epsilon, m)$};
        \filldraw[red] (C) circle (1.5pt) node[above right] {$c = (m,m)$};
    \end{tikzpicture}
    \vspace{0.2cm}

    (a) $\max$ acts on $\{a,b\}$ directly to get $\{a,b, c\}$.
\end{minipage}\hfill
\begin{minipage}{0.48\textwidth}
    \centering
    \begin{tikzpicture}[scale=1.1]

        \coordinate (O) at (0,0);
        \coordinate (A) at (-1.8, 1.2);
        \coordinate (B) at (1.8, -1.5);
        \coordinate (C) at (1.8, 1.2);

        \draw[thick, blue] (A) -- (B);
        \draw[dotted,gray] (A) -- (C) -- (B);

        \coordinate (P2) at ($(A)!(C)!(B)$);

        \draw[dashed, red, thick] (C) -- (P2)
          node[midway, below right=2pt] {$\delta_{new}$};

        \coordinate (dirC2) at ($(P2)!5pt!(C)$);
        \coordinate (dirB2) at ($(P2)!5pt!(B)$);
        \coordinate (corner2) at ($(dirC2)+(dirB2)-(P2)$);
        \draw[red, thin] (dirC2) -- (corner2) -- (dirB2);

        \filldraw[black] (A) circle (1.5pt) node[above left] {$a' = W a$};
        \filldraw[black] (B) circle (1.5pt) node[below] {$b' = W b$};
        \filldraw[red] (C) circle (1.5pt) node[above] {$c' = \max(a', b')$};

        \path (-1.8, -1.5) rectangle (1.8, 3.8);
    \end{tikzpicture}
    \vspace{0.2cm}

    (b) Apply a Gaussian map, then max. The triangle is drawn schematically
    in its two-dimensional plane.
\end{minipage}
\caption{Fix $m>0$ and $0<\epsilon\le m/2$. In (a), the two-point family
has radius and convex margin $\Theta(m)$. Adding its coordinate-wise max
gives convex margin $\Theta(\epsilon)$, so the radius-to-margin ratio
diverges as $\epsilon/m\to0$. In (b), let $W\in\mathbb R^{d\times2}$
have independent standard Gaussian entries. With probability
$1-\exp(-\Omega(d))$, both the new radius and convex margin are
$\Theta(\sqrt d\,m)$, and their ratio is $O(1)$. The right angle at
$c'=\max(a',b')$ follows because $c'-a'$ and $c'-b'$ have disjoint
coordinate supports.}
\label{fig:convex_margin_gaussian}
\end{figure}

In our GNN framework, a direct analysis would need to study the effect of max on a family of representation vectors. The issue is that the max operation alone can drastically change the convex margin from bounded away from zero to nearly $0$. We already see such an example in \eqref{eq:f_max_0_convex_margin}, where the max family contains repeated points. However, even if the max family contains all distinct points, the convex margin can still become very small, as illustrated in \Cref{fig:convex_margin_gaussian}, leading to a ratio $\rho/\delta$ that can tend to infinity. Interestingly, if one instead looks at max on a Gaussian transformed representation, the convex margin is still well bounded, and in particular the ratio $\rho/\delta$ can be successively bounded. This is one of the key observations in our analysis. In our GNN framework, the Gaussian map acts on the representation of layer $i$ to get representation of layer $i+1$, and then max is applied on layer $i+1$. Hence, we can study the composed effect of max with Gaussian directly acting on layer $i$. This leads to a change of object of study, as we mentioned before in \Cref{rmk:study_object}.

\subsubsection{Technical preparation}   \label{sec:max_Gauss_prep}
Let $W \in \mathbb{R}^{d \times n}$ have i.i.d.\ standard Gaussian rows
$w_1,\ldots,w_d\sim\Gauss(0,I_n)$.  For every nonempty subfamily
$A\subseteq\Fcal$, define
\[
    A(g):=\max_{v\in A}\inp{v}{g},
    \qquad
    A^W:=\bigl(A(w_1),\ldots,A(w_d)\bigr)\in\mathbb R^d.
\]
The labelled Gaussian--max family is
\begin{equation}
\label{eq:def_gaussian_max_family}
    \Gcal
    :=
    \bigl(A^W\bigr)_{\emptyset\ne A\subseteq\Fcal}.
\end{equation}
Repeated empirical vectors are kept as separate labelled occurrences.
For notational economy, when no confusion can arise we identify the label
$A\subseteq\Fcal$ with its empirical vector $A^W\in\Gcal$.  Thus its $i$-th
coordinate is $A(w_i)$, while $A(g)$ denotes the corresponding max function
at a generic Gaussian vector $g\sim\Gauss(0,I_n)$.

The radius and convex-margin calculations below involve
\begin{itemize}
    \item the squared norm
        \begin{equation}
        \label{eq:def_random_radius_A}
            \norm{A}_2^2
            =
            \sum_{i=1}^d A(w_i)^2
            =
            \sum_{i=1}^d
            \left(\max_{v\in A}\inp{v}{w_i}\right)^2;
        \end{equation}
    \item for
        $x=\sum_{B\in\Gcal,\,B\ne A}\lambda_BB
        \in\convex(\Gcal\setminus\{A\})$, the squared distance
        \begin{equation}
        \label{eq:def_distance_A}
            \norm{A-x}_2^2
            =
            \sum_{i=1}^d\bigl(A(w_i)-x(w_i)\bigr)^2,
        \end{equation}
        where
        \[
            x(w_i)
            :=
            \sum_{B\in\Gcal,\,B\ne A}\lambda_B B(w_i).
        \]
\end{itemize}
The rows $w_i$ are independent, so these expressions are sums of independent
random variables whenever the coefficients $\lambda_B$ are fixed independently
of $W$.  The empirical closest point may depend on $W$; in
\Cref{prop:max_Gauss_convex_margin_bound} we avoid this issue by first choosing
a convex combination in function space.

Below we prove a collection of properties that will be important for later analysis. Throughout this section we let $p = |\Fcal| \ge 2$, and $q = |\Gcal| \le 2^p$, $\rho = \rho(\Fcal)$ and $\delta = \delta(\Fcal)$.

\begin{lemma}[Properties of $A$ as a max function]
\label{lem:A_g_properties}
	Let  $g \sim \Gauss(0, I_n)$.  For any non-empty subset $A \subseteq \Fcal$,   $A(g)$ satisfies the following properties:
    \begin{enumerate}
        \item $A(g)$ is $\rho$-Lipschitz.
        \item $0 \le \Ex{A(g)} \le \rho \sqrt{2 \log p} = O(\rho\sqrt{\log p})$.
        \item  $\|A(g) - \Ex{A(g)}\|_{\psi_2} \le O(\rho)$.
        \item  $\|A(g)\|_{\psi_2} \le O(\rho \sqrt{\log p})$.
        \item  $\|A(g)^2\|_{\psi_1} \le O(\rho^2 \log p)$.
    \end{enumerate}
\end{lemma}

\begin{proof}
    \textit{1.} Let $g_1, g_2 \in \mathbb{R}^n$ be two arbitrary vectors. Let $v_1, v_2 \in A$ be the respective maximizers, i.e.,
    $A(g_i) = \inp{v_i}{g_i}$ for $i=1,2$.
    Then, by the choice of $v_1$ and the Cauchy-Schwarz inequality,
    \begin{align*}
        A(g_1) - A(g_2)
        &= \inp{v_1}{g_1} - \inp{v_2}{g_2} \\
        &\le \inp{v_1}{g_1} - \inp{v_1}{g_2} \\
        &= \inp{v_1}{g_1 - g_2} \\
        &\le \norm{v_1}_2 \norm{g_1 - g_2}_2 \le \rho \norm{g_1 - g_2}_2.
    \end{align*}
    By symmetry, $A(g_2) - A(g_1) \le \rho \norm{g_1 - g_2}_2$ also holds, proving the function is $\rho$-Lipschitz.

    \textit{2.} For any $v \in A$, the dot product $\inp{v}{g}$ is a Gaussian random variable distributed as $\Gauss(0, \|v\|_2^2)$. Since $\|v\|_2^2 \le \rho^2$ and the subset $A$ contains at most $|\Fcal| = p$ vectors, we can apply \Cref{fact:gaussian_max}  to bound the expected maximum:
    \[
        0 = \Ex{\inp{v}{g}} \le \Ex{A(g)}  \le \rho \sqrt{2 \log p}.
    \]

    \textit{3.} Because $g \sim \Gauss(0, I_n)$ is a standard Gaussian vector and $A(g)$ is $\rho$-Lipschitz (Property 1), \Cref{fact:gaussian_lipschitz_subgaussian} directly implies the bound.

    \textit{4.} This follows by applying the triangle inequality for Orlicz norms, combined with Property 2 and 3.

    \textit{5.}  This follows by applying \Cref{fact:subgaussian_product}  with Property 4.
\end{proof}

\subsubsection{Radius}  \label{sec:max_Gauss_radius}

With the preparation in \Cref{lem:A_g_properties}, by applying the Bernstein inequality and union bound, we can easily get a bound for the radius.  Recall $p = |\Fcal|$ and $q = |\Gcal|$.

\begin{proposition}
\label{prop:max_Gauss_radius_bound}
    There exist absolute constants $C, c > 0$ such that,
    \[
        \Prob{\rho(\Gcal) \le C \rho \sqrt{d \log p}} \ge 1 - 2 q \exp(-c d).
    \]
\end{proposition}

\begin{proof}
    Let $X_i := A(w_i)^2$.
    By \eqref{eq:def_random_radius_A}, we can write $\norm{A}_2^2 = \sum_{i=1}^d X_i$.
    By \Cref{lem:A_g_properties} (Property 5), each summand $X_i$ is a sub-exponential random variable. Using \Cref{fact:orlicz_expectation} to bound the expectation, we have $\Ex{X_i} \le \|X_i\|_{\psi_1} \le K := C_1 \rho^2 \log p$, for some absolute constant $C_1 > 0$.
    Consequently, the sum of their expectations is bounded by $\sum_{i=1}^d \Ex{X_i} \le dK$.

    By \Cref{fact:centering_orlicz}, the centered variables $X_i - \Ex{X_i}$ remain sub-exponential with their $\psi_1$-norms bounded by $O(K)$. We apply Bernstein's inequality (\Cref{fact:bernstein_subexp}) to the sum $\sum_{i=1}^d X_i$ with deviation $a = d K$:
    \[
        \Prob{ \sum_{i=1}^d X_i - \sum_{i=1}^d \Ex{X_i} \ge d K }
        \le 2 \exp \left( -c_2 \min \left( \frac{(d K)^2}{d K^2}, \frac{d K}{K} \right) \right) = 2 \exp(-c_2 d).
    \]
    Whenever this upper tail event does not occur, we can bound the empirical squared norm by:
    \[
        \|A\|_2^2 = \sum_{i=1}^d X_i < \sum_{i=1}^d \Ex{X_i} + d K \le d K + d K = 2 d K.
    \]
    Substituting $K = C_1 \rho^2 \log p$, we get $\|A\|_2^2 \le 2 C_1 d \rho^2 \log p$, which implies $\|A\|_2 \le \sqrt{2 C_1} \rho \sqrt{d \log p}$.

    Setting $C = \sqrt{2 C_1}$, we have proved that for a single fixed subset $A \in \Gcal$:
    \[
        \Prob{\norm{A}_2 \le C \rho \sqrt{d \log p}} \ge 1 - 2 \exp(-c d),
    \]
    where $c = c_2 > 0$ is an absolute constant.
    The proof then finishes by applying a union bound over all $|\Gcal| = q$ subsets.
\end{proof}

\subsubsection{Convex Margin}  \label{sec:max_Gauss_convex_margin}

By the formula \eqref{eq:def_distance_A}, a first step is to understand ${\mathbb E}_W[{\norm{A-x}_2^2}]$ where $x \in \operatorname{conv}(\Gcal \setminus \{A\})$ is arbitrary. This requires us to understand ${\mathbb E}_g[{(A(g) - x(g))^2}]$ where $g \sim \Gauss(0, I_n)$. Although this seems similar to the radius calculation, here we seek a \emph{lower bound} for the convex margin rather than an upper bound for the radius. For this purpose, we first find a point at which $A$ and $x$ separate.

\begin{lemma}
\label{lem:pointwise_separation}
Let $\Fcal\subset\mathbb{R}^n$ be a finite family with
$p=|\Fcal|\ge2$, radius $\rho=\rho(\Fcal)$, and convex margin
$\delta=\delta(\Fcal)>0$. Fix a non-empty subfamily $A\subseteq\Fcal$.
Let $(\lambda_B)_{B\ne A}$ be any deterministic convex coefficients over
non-empty subfamilies $B\subseteq\Fcal$, $B\ne A$, and define
\[
    x(g):=\sum_{B\ne A}\lambda_B B(g),
    \qquad
    B(g):=\max_{v\in B}\inp{v}{g}.
\]
Then there exists a unit vector
$u\in\operatorname{span}(\Fcal)$, depending on $A$ and on the coefficients
$(\lambda_B)$, such that
\[
    |A(u)-x(u)|\ge \eta_{\mathrm{sep}},
    \qquad
    \eta_{\mathrm{sep}}:=\frac{\delta^2}{2p(\delta+2\rho p)}.
\]
\end{lemma}

\begin{proof}
For each $v\in\Fcal$, \Cref{lem:convex_margin_equivalence} gives a unit vector
$u_v\in\operatorname{span}(\Fcal)$ such that
\[
    \inp{u_v}{v-v'}\ge\delta,
    \qquad \forall\,v'\in\Fcal\setminus\{v\}.
\]
In particular, $v$ is the unique maximizer of $v'\mapsto\inp{v'}{u_v}$ over
$\Fcal$. Define
\[
    \theta:=\frac{\delta}{2p(\delta+2\rho p)},
    \qquad
    s_v:=\sum_{B\ne A,\,v\notin B}\lambda_B,
    \quad v\in A.
\]
We split into two cases.

\textbf{Case 1.} Suppose there exists $v\in A$ with $s_v\ge\theta$. Since
$v$ uniquely maximizes along $u_v$, we have $A(u_v)=\inp{v}{u_v}$. Moreover,
if $v\notin B$, then $A(u_v)-B(u_v)\ge\delta$, while if $v\in B$, then
$B(u_v)=A(u_v)$. Thus
\[
    A(u_v)-x(u_v)
    =\sum_{B\ne A}\lambda_B(A(u_v)-B(u_v))
    \ge \delta s_v
    \ge \delta\theta
    =\eta_{\mathrm{sep}}.
\]
Taking $u=u_v$ proves the claim in this case.

\textbf{Case 2.} Suppose $s_v<\theta$ for every $v\in A$. If $A=\Fcal$,
then every $B\ne A$ misses at least one element of $A$, so
\[
    \sum_{v\in A}s_v\ge\sum_{B\ne A}\lambda_B=1.
\]
But $\sum_{v\in A}s_v<|A|\theta\le p\theta\le1/2$, a contradiction.
Hence $A\subsetneq\Fcal$.

The total weight of subfamilies $B$ which do not contain $A$ is at most
$\sum_{v\in A}s_v<p\theta$. Consequently,
\[
    \sum_{B\supsetneq A}\lambda_B>1-p\theta.
\]
For each $v'\notin A$, set
\[
    t_{v'}:=\sum_{B\supsetneq A,\,v'\in B\setminus A}\lambda_B.
\]
Since each $B\supsetneq A$ contains at least one element outside $A$,
\[
    \sum_{v'\notin A}t_{v'}
    \ge \sum_{B\supsetneq A}\lambda_B
    >1-p\theta.
\]
Thus there exists $v'\notin A$ with
$t_{v'}\ge(1-p\theta)/p$. Consider the direction $u_{v'}$. If
$B\supsetneq A$ and $v'\in B\setminus A$, then
$B(u_{v'})-A(u_{v'})\ge\delta$. If $B\supseteq A$ and $v'\notin B$, then
$B(u_{v'})\ge A(u_{v'})$. Finally, if $B\not\supseteq A$, then
$|B(u_{v'})-A(u_{v'})|\le2\rho$, and the total weight of such $B$ is at most
$p\theta$. Therefore
\begin{align*}
    x(u_{v'})-A(u_{v'})
    &\ge \delta\frac{1-p\theta}{p}-2\rho p\theta \\
    &= \frac{\delta}{p}-\theta(\delta+2\rho p)
     = \frac{\delta}{2p}
     \ge \eta_{\mathrm{sep}}.
\end{align*}
Taking $u=u_{v'}$ proves the claim.
\end{proof}

Next, let $g \sim \Gauss(0,I_n)$ and lower-bound
$\Ex{(A(g)-x(g))^2}$. The argument is a continuity argument. Given the
separation witness $u$ from \Cref{lem:pointwise_separation}, we choose a
neighborhood of $u$ on which the separation persists, and then lower-bound
the Gaussian probability of this neighborhood.

\begin{lemma}
\label{lem:expected_L2_separation}
Let $\Fcal\subset\mathbb{R}^n$ be a finite family with
$p=|\Fcal|\ge2$, radius $\rho=\rho(\Fcal)$, and convex margin
$\delta=\delta(\Fcal)>0$. Let $g\sim\Gauss(0,I_n)$. There exists an absolute
constant $c_0>0$ such that for every non-empty $A\subseteq\Fcal$ and every
choice of deterministic convex coefficients $(\lambda_B)_{B\ne A}$,
\[
    \mathbb{E}_g\bigl[|A(g)-x(g)|^2\bigr]\ge \Delta^2,
    \qquad
    x(g):=\sum_{B\ne A}\lambda_B B(g),
\]
where
\[
    \Delta:=\frac{\eta_{\mathrm{sep}}}{2}
    \left(\frac{c_0\eta_{\mathrm{sep}}}{\rho\sqrt p}\right)^{p/2},
\]
and \(\eta_{\mathrm{sep}}\) is the separation scale defined in
\Cref{lem:pointwise_separation}.
\end{lemma}

\begin{proof}
Let $u\in\operatorname{span}(\Fcal)$ be the unit vector from
\Cref{lem:pointwise_separation}. Define
\[
    K(u):=\left\{g\in\mathbb{R}^n:
    |\inp{g-u}{v}|\le\frac{\eta_{\mathrm{sep}}}{4}\text{ for all }v\in\Fcal\right\}.
\]
For every $g\in K(u)$ and every non-empty $B\subseteq\Fcal$,
\[
    |B(g)-B(u)|\le\max_{v\in B}|\inp{g-u}{v}|
    \le \frac{\eta_{\mathrm{sep}}}{4}.
\]
The same bound holds for $|x(g)-x(u)|$ by convexity. Therefore,
\[
    |A(g)-x(g)|
    \ge |A(u)-x(u)|-|A(g)-A(u)|-|x(g)-x(u)|
    \ge \frac{\eta_{\mathrm{sep}}}{2}
\]
for every $g\in K(u)$.

It remains to lower bound $\Prob{g\in K(u)}$. Let
$U=\operatorname{span}(\Fcal)$ and $r=\dim(U)$. Since $\delta>0$ and
$p\ge2$, we have $1\le r\le p$. Let $g_U$ be the projection of $g$ onto $U$.
Then $g_U\sim\Gauss(0,I_r)$ inside $U$. Also, since
$\Fcal\setminus\{v\}$ is non-empty for each $v$, we have
$\delta\le 2\rho$, and hence $\eta_{\mathrm{sep}}\le\delta/(2p)\le\rho$. Thus
$a:=\eta_{\mathrm{sep}}/(4\rho)\in(0,1]$. If $\|g_U-u\|_2\le a$, then for every
$v\in\Fcal$,
\[
    |\inp{g-u}{v}|=|\inp{g_U-u}{v}|
    \le \|g_U-u\|_2\|v\|_2
    \le a\rho
    =\frac{\eta_{\mathrm{sep}}}{4},
\]
so $g\in K(u)$. By the shifted small-ball bound, after decreasing the
absolute constant if necessary,
\[
    \Prob{g\in K(u)}
    \ge \Prob{\|g_U-u\|_2\le\frac{\eta_{\mathrm{sep}}}{4\rho}}
    \ge \left(\frac{c_0\eta_{\mathrm{sep}}}{\rho\sqrt p}\right)^p.
\]
Consequently,
\[
    \mathbb{E}_g\bigl[|A(g)-x(g)|^2\bigr]
    \ge \frac{\eta_{\mathrm{sep}}^2}{4}\Prob{g\in K(u)}
    \ge \frac{\eta_{\mathrm{sep}}^2}{4}
    \left(\frac{c_0\eta_{\mathrm{sep}}}{\rho\sqrt p}\right)^p
    =\Delta^2.  \qedhere
\]
\end{proof}

With this, by a similar argument as in \Cref{sec:max_Gauss_radius}, we can understand the expected norm.

\begin{lemma}
\label{lem:convex_margin_concentration_fixed}
Let $\Fcal\subset\mathbb{R}^n$ be a finite family with
$p=|\Fcal|\ge2$, radius $\rho=\rho(\Fcal)$, and convex margin
$\delta=\delta(\Fcal)>0$. Fix a non-empty $A\subseteq\Fcal$ and deterministic
convex coefficients $(\lambda_B)_{B\ne A}$, independent of $W$. Define
\[
    A^W := (A(w_1),\ldots,A(w_d))\in\mathbb{R}^d,
    \qquad
    x^W := (x(w_1),\ldots,x(w_d))\in\mathbb{R}^d,
\]
where $x(g)=\sum_{B\ne A}\lambda_B B(g)$. Then there exists an absolute
constant $c>0$ such that
\[
    \Prob{\|A^W-x^W\|_2^2\le\frac{d}{2}\Delta^2}
    \le
    2\exp\left(-c d\frac{\Delta^4}{\rho^4\log^2 p}\right),
\]
where $\Delta$ is the quantity from \Cref{lem:expected_L2_separation}.
\end{lemma}

\begin{proof}
Let
\[
    Y_i:=(A(w_i)-x(w_i))^2,
    \qquad i=1,\ldots,d.
\]
Then $\|A^W-x^W\|_2^2=\sum_{i=1}^dY_i$, and
\Cref{lem:expected_L2_separation} gives
$\mathbb{E}Y_i\ge\Delta^2$.

By \Cref{lem:A_g_properties}, for every non-empty $B\subseteq\Fcal$,
\[
    \|B(w_i)\|_{\psi_2}\le C\rho\sqrt{\log p}.
\]
Since $x(w_i)$ is a deterministic convex combination of the variables
$B(w_i)$,
\[
    \|x(w_i)\|_{\psi_2}\le C\rho\sqrt{\log p}.
\]
Thus
\[
    \|A(w_i)-x(w_i)\|_{\psi_2}\le C\rho\sqrt{\log p},
\]
and by the product rule for sub-Gaussians,
\[
    \|Y_i\|_{\psi_1}\le K:=C_1\rho^2\log p.
\]
In particular, $\Delta^2\le\mathbb{E}Y_i\le K$ after increasing $C_1$ if
necessary. Applying Bernstein's inequality to the centered variables
$Y_i-\mathbb{E}Y_i$ with deviation $d\Delta^2/2$ gives
\begin{align*}
    \Prob{\sum_{i=1}^dY_i\le\frac{d}{2}\Delta^2}
    &\le
    2\exp\left[-c_2\min\left(
        \frac{d\Delta^4}{K^2},
        \frac{d\Delta^2}{K}
    \right)\right] \\
    &\le
    2\exp\left(-c d\frac{\Delta^4}{\rho^4\log^2p}\right),
\end{align*}
where the last step uses $\Delta^2\le K$.
\end{proof}

Lastly, we lower bound the convex margin $\delta(\Gcal)$. Since the number of $x$ is infinite, the union bound is not directly applicable over $\norm{A-x}_2$. To bypass this, we consider the equivalent formulation via inner product gap in \Cref{lem:convex_margin_equivalence}, which as we pointed out has the nice property of being a finite collection of constraints.

\begin{proposition}
\label{prop:max_Gauss_convex_margin_bound}
Let $\Fcal\subset\mathbb{R}^n$ be a finite family with
$p=|\Fcal|\ge2$, radius $\rho=\rho(\Fcal)$, and convex margin
$\delta=\delta(\Fcal)>0$. Let
\[
    \Gcal=\max(W(\Fcal))
\]
be the labelled family of empirical vectors indexed by non-empty subfamilies
$A\subseteq\Fcal$, and let $q=|\Gcal|\le2^p$. There exist absolute
constants $C',c>0$ such that
\[
    \Prob{
    \delta(\Gcal)
    \ge
    \frac{\sqrt d\,\Delta^2}{C'\rho\sqrt{\log p}}
    }
    \ge
    1-6q^2\exp\left(-c d\frac{\Delta^4}{\rho^4\log^2p}\right),
\]
where $\Delta$ is defined in \Cref{lem:expected_L2_separation}.
\end{proposition}

\begin{proof}
For a non-empty $A\subseteq\Fcal$, write
\[
    f_A(g):=A(g)=\max_{v\in A}\inp{v}{g},
    \qquad g\sim\Gauss(0,I_n).
\]
Let $\gamma_n$ denote the standard Gaussian measure on $\mathbb{R}^n$, and
work in the Hilbert space $L^2(\gamma_n)$. For each $A$, let $\pi_A$ be the
projection of $f_A$ onto the compact convex set
\[
    \operatorname{conv}\{f_B:B\ne A,\ B\subseteq\Fcal,\ B\ne\emptyset\}
    \subset L^2(\gamma_n).
\]
Choose once and for all a representation
\[
    \pi_A=\sum_{B\ne A}\lambda_{A,B}f_B,
    \qquad
    \lambda_{A,B}\ge0,
    \qquad
    \sum_{B\ne A}\lambda_{A,B}=1.
\]
These coefficients depend only on the deterministic input family $\Fcal$ and
are independent of $W$.

For the empirical vectors, define
\[
    f_A^W := (f_A(w_1),\ldots,f_A(w_d)),
    \qquad
    \pi_A^W := (\pi_A(w_1),\ldots,\pi_A(w_d)),
    \qquad
    V_A^W := f_A^W-\pi_A^W.
\]
By \Cref{lem:convex_margin_concentration_fixed}, applied with
$x=\pi_A$, for each fixed $A$,
\begin{equation}
\label{eq:VA_emp_lower}
    \Prob{\|V_A^W\|_2^2\le\frac{d}{2}\Delta^2}
    \le
    2\exp\left(-c_1 d\frac{\Delta^4}{\rho^4\log^2p}\right).
\end{equation}

Next fix $B\ne A$. By the projection theorem in $L^2(\gamma_n)$,
\[
    \mathbb{E}_{g}\bigl[(f_A(g)-\pi_A(g))(f_B(g)-\pi_A(g))\bigr]
    =\inp{f_A-\pi_A}{f_B-\pi_A}_{L^2(\gamma_n)}
    \le0.
\]
Let
\[
    Z_i:=(f_A(w_i)-\pi_A(w_i))(f_B(w_i)-\pi_A(w_i)).
\]
Since $\pi_A$ is a convex combination of the functions $f_{B'}$, \Cref{lem:A_g_properties} and the product rule for sub-Gaussians imply
\[
    \|Z_i\|_{\psi_1}\le K:=C_2\rho^2\log p.
\]
Also, as in the proof of \Cref{lem:convex_margin_concentration_fixed},
$\Delta^2\le K$ after increasing $C_2$ if necessary. Bernstein's inequality
for the upper tail gives
\begin{equation}
\label{eq:cross_emp_upper}
    \Prob{\sum_{i=1}^d Z_i\ge\frac{d}{4}\Delta^2}
    \le
    2\exp\left(-c_2 d\frac{\Delta^4}{\rho^4\log^2p}\right).
\end{equation}

Assume now that the events complementary to
\eqref{eq:VA_emp_lower} and \eqref{eq:cross_emp_upper} hold for a fixed
$A$ and all $B\ne A$. Then, for every $B\ne A$,
\begin{align*}
    \inp{V_A^W}{f_A^W-f_B^W}
    &= \inp{V_A^W}{f_A^W-\pi_A^W}
       -\inp{V_A^W}{f_B^W-\pi_A^W} \\
    &= \|V_A^W\|_2^2
       -\sum_{i=1}^d(f_A(w_i)-\pi_A(w_i))(f_B(w_i)-\pi_A(w_i)) \\
    &\ge \frac{d}{2}\Delta^2-\frac{d}{4}\Delta^2
     = \frac{d}{4}\Delta^2.
\end{align*}

On the radius event from \Cref{prop:max_Gauss_radius_bound},
\[
    \rho(\Gcal)\le C_r\rho\sqrt{d\log p}.
\]
Since $\pi_A^W$ is a convex combination of empirical vectors in
$\Gcal$,
\[
    \|V_A^W\|_2
    \le \|f_A^W\|_2+\|\pi_A^W\|_2
    \le 2\rho(\Gcal)
    \le 2C_r\rho\sqrt{d\log p}.
\]
Therefore the unit vector
\[
    u_A:=\frac{V_A^W}{\|V_A^W\|_2}
\]
satisfies, for every $B\ne A$,
\[
    \inp{u_A}{f_A^W-f_B^W}
    \ge
    \frac{d\Delta^2/4}{2C_r\rho\sqrt{d\log p}}
    =
    \frac{\sqrt d\,\Delta^2}{8C_r\rho\sqrt{\log p}}.
\]
By \Cref{lem:convex_margin_equivalence}, this gives the desired convex margin lower
bound for the point indexed by $A$.

Finally, take a union bound over all $A$ for \eqref{eq:VA_emp_lower}, over
all ordered pairs $(A,B)$ with $A\ne B$ for \eqref{eq:cross_emp_upper}, and
over the radius event. Decreasing $c$ and increasing the numerical constant
if necessary, the total failure probability is at most
\[
    6q^2\exp\left(-c d\frac{\Delta^4}{\rho^4\log^2p}\right).
\]
Setting $C'=8C_r$ completes the proof.
\end{proof}

\subsection{Layerwise Induction for the Full Max-GNN}
\label{sec:full_layers}

We now combine the results in \Cref{sec:types} and the analysis in this section to prove \Cref{thm:unconditional_collision_avoidance_minimal}.

Recall $N_L$ is defined in equation \eqref{eq:def_N}, and type representation vectors are defined in \Cref{def:type_vectors}. For notational simplicity, we denote:
\[
    W_0 = E_{\mathrm{emb}}, \quad W_r = W^{(r)}, \quad \forall\ r \ge 1,
\]
where all $W_i$ have i.i.d.\ standard Gaussian entries and are mutually independent.

Since there is nothing to prove for $k=1$ or $L=0$, assume $k \ge 2$ and $L\ge 1$.

All families below are labelled families; repeated vectors are kept as
separate labelled occurrences. Let
\[
    C_0=(e_1,\ldots,e_k)\subset\mathbb{R}^k
\]
be the initial labelled point features. Define recursively,
\[
    \Fcal_{i+1}:=W_i(C_i), \quad C_{i+1}:=\Fcal_{i+1}\times\Fcal_{i+1}^{\max}.
\]
Clearly,
\[
    |C_i| \le N_i, \quad\forall\ i \ge 0.
\]
By definition, there is a clear correspondence between types in $\mathcal T_{i,k}$ and vectors in $C_i$, since both are defined by the same recursive formula.
Intuitively, $C_i$ denotes the family of representation vectors for types in $\mathcal T_{i,k}$, and each vector in $C_i$ is labelled by the corresponding type in $\mathcal T_{i,k}$.

By choice, $C_0$ is a family of \emph{distinct} vectors. The main claim of \Cref{thm:unconditional_collision_avoidance_minimal} which we are about to prove, is that with high probability every family $C_i$ consists of distinct representation vectors, as long as we choose the hidden dimension to be sufficiently large.

We now state a quantitative version of \Cref{thm:unconditional_collision_avoidance_minimal}.

\begin{theorem}
\label{thm:full_layer_bound}
There exist absolute
constants \(A,C>0\) such that for every \(\epsilon\in(0,1)\), if the hidden dimension
\[
    d\ge 2^{C N_{L-1}^3}\log\left(\frac{2}{\epsilon}\right),
\]
then, with probability at least \(1-\epsilon\), for every $1 \le i \le L$,
\[
    \rho(C_i)
    \le
    d^{i/2}2^{A N_{i-1}},
    \qquad
    \delta(C_i)
    \ge
    d^{i/2}2^{-A N_{i-1}^3} > 0.
\]
In particular, the random Gaussian
Max-GNN is type-injective up to depth \(L\).
\end{theorem}
\begin{proof}
We repeatedly apply \Cref{prop:concat_param},
\Cref{prop:max_Gauss_radius_bound}, and
\Cref{prop:max_Gauss_convex_margin_bound}.  The purpose of the
proof is to make the layerwise induction quantitative.

For every \(i\), define
\[
    p_i:=|C_i|,
    \qquad
    \rho_i:=\rho(C_i),
    \qquad
    \delta_i:=\delta(C_i).
\]
Whenever \(\delta_i>0\), also define
\[
    r_i:=\frac{\rho_i}{\delta_i}.
\]

Let \(C_\rho,c_\delta,C_f,c_f>0\) denote absolute constants coming from the
single-layer radius and convex-margin estimates, after absorbing the absolute
constants coming from \Cref{fact:subset} and \Cref{prop:concat_param}.  Choose an absolute constant \(C_R>0\) sufficiently
large and an absolute constant \(c_\Gamma>0\) sufficiently small.  In
particular, we choose them so that the ratio and margin estimates below are
absorbed into the definitions of \(R_{i+1}\) and \(\Gamma_{i+1}\).

Define
\[
    (U_i)_{i\ge0},\qquad (\Gamma_i)_{i\ge0},\qquad (R_i)_{i\ge0}.
\]
They are used as follows: \(U_i\) will upper bound the radius \(\rho_i\),
\(R_i\) will upper bound the ratio \(r_i=\rho_i/\delta_i\), and
\(\Gamma_i\) will lower bound the convex margin \(\delta_i\).

Initialize
\[
    U_0=1,\qquad \Gamma_0=1,\qquad R_0=1.
\]
Given \(U_i,\Gamma_i,R_i\), define
\[
    \underline{\Phi}_i
    :=
    \frac{1}{16N_i^2R_i^2}
    \left(
        \frac{c_0}{8N_i^{5/2}R_i^2}
    \right)^{N_i/2},
\]
and set
\[
    U_{i+1}
    :=
    C_\rho U_i\sqrt{d\log(eN_i)},
    \qquad
    \Gamma_{i+1}
    :=
    c_\Gamma
    \Gamma_i
    \frac{\sqrt d\,\underline{\Phi}_i^2}
    {\sqrt{\log(eN_i)}},
    \qquad
    R_{i+1}
    :=
    C_R\frac{\log(eN_i)}{\underline{\Phi}_i^2}.
\]
After decreasing \(c_0\), if necessary, we may assume
\(\underline{\Phi}_i\le1\) whenever \(N_i\ge2\) and \(R_i\ge1\).  Taking
\(C_R\ge1\), it follows by induction that \(R_i\ge1\) for every \(i\).

We will use proof by induction, and the induction statement at level \(i\) is
\[
    \mathcal H_i:\qquad
    p_i\le N_i,\qquad
    \rho_i\le U_i,\qquad
    \delta_i\ge \Gamma_i >0,\qquad
    r_i\le R_i.
\]

\textbf{Base case.}
For \(i=0\), we have
    $C_0=(e_1,\ldots,e_k)\subseteq\mathbb R^k$.
Hence
\[
    p_0=N_0=k,
    \qquad
    \rho_0=1,
    \qquad
    \delta_0>1,
    \qquad
    r_0=\rho_0/\delta_0<1.
\]
Therefore,  \(\mathcal H_0\) holds.

\textbf{Induction step.}
Assume that \(\mathcal H_i\) holds for some \(0\le i<L\).  We prove that,
except on a layerwise bad event of conditional probability at most \(P_i\),
the statement \(\mathcal H_{i+1}\) holds.

Since all Gaussian matrices are mutually independent, the single layer estimates are applicable. Firstly,
we rewrite the separation parameter in \Cref{lem:expected_L2_separation} as
\[
    \Delta_i=\rho_i\Phi(p_i,r_i),
\]
where
\[
    \Phi(p,r)
    :=
    \frac{\alpha(p,r)}{2}
    \left(\frac{c_0\alpha(p,r)}{\sqrt p}\right)^{p/2},
    \qquad
    \alpha(p,r):=\frac{1}{2pr+4p^2r^2}.
\]
Since clearly \(\delta_i\le2\rho_i\), we have \(r_i\ge1/2\).  Also \(p_i\ge k\ge2\),
so \(p_i r_i\ge1\).  Hence, by induction hypothesis,
\[
    \alpha(p_i,r_i)
    =
    \frac{1}{2p_ir_i+4p_i^2r_i^2}
    \ge
    \frac{1}{8p_i^2r_i^2}
    \ge
    \frac{1}{8N_i^2R_i^2}.
\]
Therefore, after decreasing \(c_0\) if necessary so that the base inside the
power is at most \(1\), the inequalities \(p_i\le N_i\) and \(R_i\ge1\) imply
\begin{equation}
\label{eq:Phi_under_explicit_radius_convex_margin}
    \Phi(p_i,r_i)
    \ge
    \underline{\Phi}_i.
\end{equation}

By \Cref{prop:max_Gauss_radius_bound} and \Cref{prop:max_Gauss_convex_margin_bound}, together with \Cref{fact:subset} and \Cref{prop:concat_param}, the following
holds conditionally on the previous layers.  Except on an event of conditional
probability at most
\begin{equation}
\label{eq:layer_fail_explicit_radius_convex_margin}
    P_i
    \le
    C_f2^{2N_i}
    \exp\left(
        -c_f d\frac{\underline{\Phi}_i^4}{\log^2(eN_i)}
    \right),
\end{equation}
we have simultaneously
\[
    \rho_{i+1}
    \le
    C_\rho\rho_i\sqrt{d\log(eN_i)},
    \qquad
    \delta_{i+1}
    \ge
    c_\delta
    \frac{\rho_i\sqrt d\,\underline{\Phi}_i^2}
    {\sqrt{\log(eN_i)}}.
\]
Moreover,
\[
    p_{i+1}
    =
    |\Fcal_{i+1}|\,|\Fcal_{i+1}^{\max}|
    \le
    p_i2^{p_i}
    \le
    N_i2^{N_i}
    =
    N_{i+1}.
\]

On this layerwise desired event, the radius bound and the induction hypothesis
\(\rho_i\le U_i\) give
\[
    \rho_{i+1}
    \le
    C_\rho U_i\sqrt{d\log(eN_i)}
    =
    U_{i+1}.
\]
The ratio bound follows by cancellation of \(\rho_i\):
\[
    r_{i+1}
    =
    \frac{\rho_{i+1}}{\delta_{i+1}}
    \le
    \frac{C_\rho}{c_\delta}
    \frac{\log(eN_i)}{\underline{\Phi}_i^2}
    \le
    C_R\frac{\log(eN_i)}{\underline{\Phi}_i^2}
    =
    R_{i+1},
\]
where \(C_R\) was chosen sufficiently large.

It remains to prove the lower bound on \(\delta_{i+1}\).  Since
\(\delta_i\le2\rho_i\) and \(\delta_i\ge\Gamma_i\) by \(\mathcal H_i\), we
have
    $\rho_i\ge\frac{\Gamma_i}{2}$.
Therefore
\[
    \delta_{i+1}
    \ge
    c_\delta
    \frac{\rho_i\sqrt d\,\underline{\Phi}_i^2}
    {\sqrt{\log(eN_i)}}
    \ge
    \frac{c_\delta}{2}
    \Gamma_i
    \frac{\sqrt d\,\underline{\Phi}_i^2}
    {\sqrt{\log(eN_i)}}
    \ge
    c_\Gamma
    \Gamma_i
    \frac{\sqrt d\,\underline{\Phi}_i^2}
    {\sqrt{\log(eN_i)}}
    =
    \Gamma_{i+1},
\]
where \(c_\Gamma\le c_\delta/2\) was chosen sufficiently small.

Thus, on the desired event for layer \(i\), all assertions in
\(\mathcal H_{i+1}\) have been verified,
this proves the induction step.

\textbf{Bounding the deterministic ratio sequence.}
We next obtain an explicit bound on \(R_i\).  From
\eqref{eq:Phi_under_explicit_radius_convex_margin}, for all \(N_i\ge2\) and
\(R_i\ge1\),
\begin{equation}
\label{eq:Phi_inverse_bound_explicit_radius_convex_margin}
    \underline{\Phi}_i^{-2}
    \le
    C_1^{N_i}N_i^{4N_i}R_i^{4N_i}
\end{equation}
for an absolute constant \(C_1>0\).

We show that one absolute constant \(A_R>0\) works at every depth:
\[
 R_i\le2^{A_RN_{i-1}^3},\qquad i\ge1.
\]
By the definition of \(R_{i+1}\) and
\eqref{eq:Phi_inverse_bound_explicit_radius_convex_margin}, there is an
absolute constant \(B>0\) such that
\[
 \log_2 R_{i+1}
 \le B N_i\log_2(eN_i)+4N_i\log_2 R_i.
\]
The base case follows from \(R_0=1\), after choosing \(A_R\)
sufficiently large. For the induction step, write \(n=N_{i-1}\), so
\(N_i=n2^n\). For every \(n\ge2\),
\[
 \frac{4N_i n^3}{N_i^3}=\frac{4n}{4^n}\le\frac12.
\]
Hence the induction hypothesis gives
\[
 \log_2 R_{i+1}
 \le B N_i\log_2(eN_i)+\frac{A_R}{2}N_i^3
 \le A_R N_i^3,
\]
where the last inequality holds for all \(N_i\ge2\) after choosing
\(A_R\ge2B\), since \(\log_2(eN_i)\le N_i^2\).
This closes the induction with a constant independent of \(i\).

Consequently, for every \(i=0,\ldots,L-1\),
\begin{equation}
\label{eq:Phi_lower_simplified_explicit}
    \underline{\Phi}_i^2
    \ge
    2^{-A_\Phi N_i^3}
\end{equation}
for an absolute constant \(A_\Phi>0\).

\textbf{Bounding the deterministic radius sequence.}
Iterating the definition of \(U_i\), for \(i\ge1\),
\[
    U_i
    =
    d^{i/2}
    C_\rho^i
    \prod_{t=0}^{i-1}
    \sqrt{\log(eN_t)}.
\]
To bound this product uniformly in depth, note that
\(\log(eN_t)\le N_t\) for \(N_t\ge2\), and
\(N_{t+1}\ge4N_t\). Consequently,
\[
 \log_2\left(C_\rho^i
       \prod_{t=0}^{i-1}\sqrt{\log(eN_t)}\right)
 \le O(i)+\frac12\sum_{t=0}^{i-1}N_t
 \le O(N_{i-1}).
\]
Here we used \(\sum_{t=0}^{i-1}N_t\le(4/3)N_{i-1}\) and
\(i\le N_{i-1}\), which also cover \(i=1\).

Therefore, after increasing an absolute constant if necessary, on the event where all induction steps succeed, \(\mathcal H_i\) gives
\[
    \rho(C_i)
    =
    \rho_i
    \le
    U_i
    \le
    d^{i/2}2^{A_\rho N_{i-1}},
    \qquad
    i=1,\ldots,L.
\]

\textbf{Bounding the deterministic convex margin sequence.}
By the definition of \(\Gamma_i\) and
\eqref{eq:Phi_lower_simplified_explicit}, for \(i\ge1\),
\[
\begin{aligned}
    \Gamma_i
    &=
    d^{i/2}
    c_\Gamma^i
    \prod_{t=0}^{i-1}
    \frac{\underline{\Phi}_t^2}
    {\sqrt{\log(eN_t)}}                                      \\
    &\ge
    d^{i/2}
    \exp(-O(i))
    \prod_{t=0}^{i-1}
    2^{-A_\Phi N_t^3}
    \exp(-O(\log\log(eN_t)))                                  \\
    &\ge
    d^{i/2}
    2^{-A_\delta\sum_{t=0}^{i-1}N_t^3}.
\end{aligned}
\]
Since \(N_t\) grows at least geometrically,
    $\sum_{t=0}^{i-1}N_t^3
    \le
    O(N_{i-1}^3)$.
Therefore, after increasing \(A_\delta\) if necessary, on the event where all induction steps succeed, \(\mathcal H_i\) gives
\[
    \delta(C_i)
    =
    \delta_i
    \ge
    \Gamma_i
    \ge
    d^{i/2}2^{-A_\delta N_{i-1}^3},
    \qquad
    i=1,\ldots,L.
\]

Combining the radius and convex-margin bounds, and increasing a single
absolute constant \(A\), we obtain, for every \(i=1,\ldots,L\),
\[
    \rho(C_i)
    \le
    d^{i/2}2^{A N_{i-1}},
    \qquad
    \delta(C_i)
    \ge
    d^{i/2}2^{-A N_{i-1}^3}.
\]

\textbf{Dimension and union bound.}
It remains to show that all layerwise good events hold simultaneously with
probability at least \(1-\epsilon\).  By
\eqref{eq:layer_fail_explicit_radius_convex_margin} and
\eqref{eq:Phi_lower_simplified_explicit}, the conditional failure probability
at layer \(i\) is at most
\[
    P_i
    \le
    C_f2^{2N_i}
    \exp\left(
        -c_f d\,2^{-A' N_i^3}\log^{-2}(eN_i)
    \right)
\]
for an absolute constant \(A'>0\).  By the union bound, it is enough to require
\(P_i\le\epsilon/L\) for every \(i=0,\ldots,L-1\).
Put \(X=N_{L-1}\ge2\). Since \(N_i\le X\) and \(L\le X\), it is
sufficient that
\[
 d\ge c_f^{-1}2^{A'X^3}\log^2(eX)
          \log\left(\frac{C_f L\,2^{2X}}{\epsilon}\right).
\]
Increasing the absolute constant \(C\) in the theorem absorbs the
polynomial and logarithmic factors in \(X\); the factor
\(\log(2/\epsilon)\) covers the failure-probability dependence.
Thus the stated width suffices uniformly in \(L\) and \(k\). In particular, \(\delta(C_i)>0\) for every \(1\le i\le L\), so the labelled type-level vectors in \(C_i\) are all distinct.  Hence the random Gaussian Max-GNN is type-injective up to depth \(L\).  This proves the theorem.
\end{proof}

\section{Training the Network}
\label{sec:training_network}

In this section we study the training part of the network. Based on the radius and convex margin guarantee we established in \Cref{sec:MAX-GNN}, we first prove that a ReLU network with sufficient hidden dimension will generate with high probability a robustly linearly separable dataset. This allows logistic regression to learn the classification task by gradient descent.

\subsection{Robust Linear Separability}   \label{sec:linear_sep}

We now analyze the final unscaled random ReLU feature matrix.  Let
\[
        G\in\mathbb R^{q\times p},
        \qquad
        \widetilde{\mathbf b}\in\mathbb R^q
\]
have independent standard Gaussian entries.  Write \(g_j\in\mathbb R^p\) for
the \(j\)-th row of \(G\), and write \(\widetilde b_j\) for the \(j\)-th
coordinate of \(\widetilde{\mathbf b}\).  For a finite family
\[
        \Fcal=(h_1,\ldots,h_m)\subseteq\mathbb R^p,
\]
define
\[
        Z\in\mathbb R^{m\times q},
        \qquad
        Z_{ij}
        :=
        \operatorname{ReLU}
        \left(
        \langle g_j,h_i\rangle+\widetilde b_j
        \right).
\]
Thus the row \(Z_{i,*}\) is the random ReLU feature vector of \(h_i\), and
the column \(Z_{*,j}\) is the restriction of the \(j\)-th scalar ReLU
coordinate to \(\Fcal\).

The goal of the next lemma is to show that, with high probability over
\((G,\widetilde{\mathbf b})\), the matrix \(Z\) interpolates every binary
labeling of \(\Fcal\).  More precisely, for every
\(y\in\{-1,+1\}^m\), we construct a readout vector
\(\beta_y\in\mathbb R^q\) such that
\[
        Z\beta_y=y.
\]
This is stronger than ordinary sign separation, and therefore implies that
\(Z\) linearly shatters \(\Fcal\) in the usual sign sense.

The proof constructs isolating columns of \(Z\).  For each point \(h_i\), the
convex margin assumption gives deterministic parameters
\((\bar g_i,\bar b_i)\) such that the scalar ReLU map
\[
        h
        \mapsto
        \operatorname{ReLU}
        \left(
        \langle \bar g_i,h\rangle+\bar b_i
        \right)
\]
is positive on \(h_i\) and zero on all other points of \(\Fcal\).  Since a
Gaussian parameter pair has positive probability of falling in a small
neighborhood of \((\bar g_i,\bar b_i)\), sufficiently many random coordinates
produce, with high probability, one isolating column for every \(h_i\).
The final linear readout is then chosen explicitly.

\begin{lemma}
\label{lem:training_by_isolating_relu_features}
Let \(\Fcal=(h_1,\ldots,h_m)\subseteq\mathbb R^p\), and let \(Z\) be the
unscaled random ReLU feature matrix defined above.  Suppose \(m=|\Fcal|\ge2\),
\[
        \rho(\Fcal)\le \rho,
        \qquad
        \delta(\Fcal)\ge \gamma>0.
\]
There exists an absolute constant \(C>0\) such that, for every
\(\varepsilon\in(0,1)\), if
\[
        q
        \ge
        \exp\left(
        C\left(m+(\rho+1)^2\right)
        \right)
        m^{m/2}
        \left(
        \frac{\rho+1}{\gamma}
        \right)^{m+1}
        \log\frac{m}{\varepsilon},
\]
then, with probability at least \(1-\varepsilon\), the matrix \(Z\)
interpolates every binary labeling of \(\Fcal\).  More precisely, for every
\(y\in\{-1,+1\}^m\), there exists \(\beta_y\in\mathbb R^q\) such that
\[
        Z\beta_y=y,
        \qquad
        \|\beta_y\|_2
        \le
        \frac{4\sqrt m}{\gamma}.
\]
Consequently, \(Z\) linearly shatters \(\Fcal\) in the sign sense, and has a geometric margin
        $\min_{i\in[m]}
        \frac{
        y_i\langle \beta_y,Z_{i,*}\rangle
        }{
        \|\beta_y\|_2
        }
        \ge
        \frac{\gamma}{4\sqrt m} > 0$.
\end{lemma}

\begin{proof}
By \Cref{lem:convex_margin_equivalence}, for every \(i\in[m]\), there exists
a unit vector \(u_i\in\mathbb R^p\) such that
\[
        \langle u_i,h_i-h_\ell\rangle\ge \gamma,
        \forall\ \ell\neq i.
\]
Let
\[
        V:=\operatorname{span}\{h_1,\ldots,h_m\},
        \qquad
        d_V:=\dim V,
\]
and let \(P_V\) denote the orthogonal projection onto \(V\).  Since
\(\delta(\Fcal)\ge\gamma>0\) and \(m\ge2\), the span \(V\) is nontrivial.
Thus,
        $1\le d_V\le m$.
Define
\[
        \bar g_i:=P_Vu_i.
\]
Then \(\|\bar g_i\|_2\le\|u_i\|_2=1\).  Since
\(h_i-h_\ell\in V\), for every \(\ell\ne i\),
\[
        \langle\bar g_i,h_i-h_\ell\rangle
        =
        \langle u_i,h_i-h_\ell\rangle
        \ge\gamma.
\]

Fix \(i\in[m]\).  Define
\[
        \bar b_i
        :=
        -\langle\bar g_i,h_i\rangle+\frac{\gamma}{2}.
\]
Then
\[
        \langle\bar g_i,h_i\rangle+\bar b_i
        =
        \frac{\gamma}{2},
\]
whereas for every \(\ell\ne i\),
\[
        \langle\bar g_i,h_\ell\rangle+\bar b_i
        =
        \langle\bar g_i,h_\ell-h_i\rangle+\frac{\gamma}{2}
        \le
        -\frac{\gamma}{2}.
\]
Therefore,
\begin{equation}    \label{eq:relu_on_gi}
\begin{cases}
        \operatorname{ReLU}
        \left(
        \langle \bar g_i,h_i\rangle+\bar b_i
        \right)
        &=
        \frac{\gamma}{2},   \\
        \operatorname{ReLU}
        \left(
        \langle \bar g_i,h_\ell\rangle+\bar b_i
        \right)
        &=
        0,
        \qquad \forall \ell\neq i.
\end{cases}
\end{equation}

We now show that a random Gaussian parameter pair has sufficiently large
probability of preserving this isolating pattern.  Set
\[
        r:=\frac{\gamma}{4(\rho+1)}.
\]
Since \(m\ge2\), for every \(i\) we may choose some \(\ell\neq i\).  Because
\(h_\ell\in\operatorname{conv}(\Fcal\setminus\{h_i\})\), we have
        $\delta(\Fcal)
        \le
        \operatorname{dist}
        \left(
        h_i,\operatorname{conv}(\Fcal\setminus\{h_i\})
        \right)
        \le
        \|h_i-h_\ell\|_2
        \le
        2\rho$.
Since \(\delta(\Fcal)\ge\gamma\), it follows that
        $\gamma\le2\rho$.
Consequently,
\[
        0<r=\frac{\gamma}{4(\rho+1)}
        \le
        \frac{\rho}{2(\rho+1)}
        <1.
\]

For each \(i\in[m]\), define the event
\[
        A_i
        :=
        \left\{
        (g,b):
        \|P_Vg-\bar g_i\|_2\le r,
        \quad
        |b-\bar b_i|\le r
        \right\}.
\]
If \((g,b)\in A_i\), then for every \(a\in[m]\),
        $\left|
        \langle g-\bar g_i,h_a\rangle+(b-\bar b_i)
        \right|
        =
        \left|
        \langle P_Vg-\bar g_i,h_a\rangle+(b-\bar b_i)
        \right|
        \le
        r(\rho+1)   =
        \frac{\gamma}{4}$.
Therefore, for every $(g,b) \in A_i$, we have
        $\langle g,h_i\rangle+b
        \ge
        \frac{\gamma}{2}-\frac{\gamma}{4}
        =
        \frac{\gamma}{4}
        >0$,
whereas for every \(\ell\neq i\),
        $\langle g,h_\ell\rangle+b
        \le
        -\frac{\gamma}{2}+\frac{\gamma}{4}
        =
        -\frac{\gamma}{4}
        <0$.
Hence,
\begin{equation}    \label{eq:Ai_separation}
    (g,b) \in A_i \Longrightarrow
    \begin{cases}
        \operatorname{ReLU}
        \left(
        \langle g,h_i\rangle+b
        \right)
        &\ge
        \frac{\gamma}{4},   \\
        \operatorname{ReLU}
        \left(
        \langle g,h_\ell\rangle+b
        \right)
        &=
        0,
        \qquad \forall \ell\neq i.
    \end{cases}
\end{equation}

It remains to lower bound \(\Prob{A_i}\) uniformly over \(i\).  Since \(P_Vg\)
is a standard Gaussian vector on the \(d_V\)-dimensional space \(V\), and
since \(b\sim N(0,1)\) is independent of \(P_Vg\), the two parts of \(A_i\)
are independent.

First, by \(\|\bar g_i\|_2\le1\), \(1\le d_V\le m\), and the
shifted Gaussian small-ball bound (\Cref{fact:gaussian_small_ball_shifted}), there exists an absolute constant \(c>0\)
such that
\[
        \Prob{\|P_Vg-\bar g_i\|_2\le r}
        \ge
        \left(
        \frac{cr}{\sqrt{d_V}}
        \right)^{d_V}
        \ge
        \left(
        \frac{cr}{\sqrt m}
        \right)^m
        =
        \exp(-O(m))m^{-m/2}r^m.
\]
In the second inequality we used \(d_V\le m\) and, after decreasing \(c\) if
necessary, \(cr\le1\).

Second,
        $|\bar b_i|
        =
        \left|
        -\langle \bar g_i,h_i\rangle+\frac{\gamma}{2}
        \right|
        \le
        \rho+\frac{\gamma}{2}$.
Thus the one-dimensional Gaussian density gives
\[
        \Prob{|b-\bar b_i|\le r}
        \ge
        c r
        \exp\left(
        -C\left(\rho+\frac{\gamma}{2}+r\right)^2
        \right)
        \ge
        r
        \exp\left(
        -O\left((\rho+1)^2\right)
        \right),
\]
where we used \(\gamma\le2\rho\) and \(r<1\).

Multiplying the two independent estimates gives, after increasing the absolute constant \(C_{\mathrm{iso}}\),
\begin{equation}
\label{eq:def_isolation_probability}
        \Prob{A_i}
        \ge
        \exp\left(
        -C_{\mathrm{iso}}\left(m+(\rho+1)^2\right)
        \right)
        m^{-m/2}
        \left(
        \frac{\gamma}{\rho+1}
        \right)^{m+1}
        =:
        p_{\mathrm{iso}}.
\end{equation}
Note that this lower bound is uniform over \(i\in[m]\).

For \(i\in[m]\) and \(j\in[q]\), let \(A_{i,j}\) denote the event that the
\(j\)-th sampled pair \((g_j,\widetilde b_j)\) belongs to \(A_i\).  If
\(A_{i,j}\) occurs, then the \(j\)-th column of \(Z\) satisfies
\[
        Z_{ij}\ge \frac{\gamma}{4},
        \qquad
        Z_{\ell j}=0
        \quad \forall \ell\neq i.
\]
In this case we say that the column \(Z_{*,j}\) isolates the point \(h_i\).

For a fixed \(i\), the probability that none of the \(q\) sampled columns
isolates \(h_i\) is at most
        $(1-p_{\mathrm{iso}})^q
        \le
        e^{-p_{\mathrm{iso}} q}$.
By the union bound,
\[
        \Prob{\exists i\in[m]\text{ such that }h_i
        \text{ is not isolated by any sampled column}}
        \le
        \sum_{i=1}^m e^{-p_{\mathrm{iso}} q}
        =
        me^{-p_{\mathrm{iso}} q}.
\]
Therefore, if
\[
        q\ge p_{\mathrm{iso}}^{-1}\log\frac{m}{\varepsilon},
\]
where \(p_{\mathrm{iso}}\) is defined in \eqref{eq:def_isolation_probability}, then with probability at
least \(1-\varepsilon\), every \(h_i\) is isolated by at least one sampled
column.

On this high-probability event, for each \(i\in[m]\), choose an index
\(j_i\in[q]\) such that
\begin{equation}    \label{eq:choose_Z}
    Z_{ij_i}\ge \frac{\gamma}{4},
        \qquad
        Z_{\ell j_i}=0
        \quad \forall \ell\neq i.
\end{equation}
Clearly, the indices \(j_1,\ldots,j_m\) are necessarily distinct.

Now fix an arbitrary labeling
        $y=(y_1,\ldots,y_m)\in\{-1,+1\}^m$.
Define \(\beta_y\in\mathbb R^q\) by
\begin{equation}    \label{eq:def_beta}
        (\beta_y)_{j_i}
        :=
        \frac{y_i}{Z_{ij_i}},
        \qquad i\in[m],
\end{equation}
and set all remaining coordinates of \(\beta_y\) equal to zero. By \eqref{eq:choose_Z} and \eqref{eq:def_beta}, a direct calculation shows
\begin{equation}    \label{eq:beta_norm}
        \|\beta_y\|_2
        \le
        \frac{4\sqrt m}{\gamma}.
\end{equation}
Furthermore, by \eqref{eq:choose_Z} and \eqref{eq:def_beta}, for every \(a\in[m]\), the \(a\)-th coordinate of \(Z\beta_y\) is
        $(Z\beta_y)_a
        =
        \sum_{j=1}^q Z_{aj}(\beta_y)_j
        =
        \sum_{i=1}^m Z_{a j_i}(\beta_y)_{j_i}
        =
        Z_{a j_a}(\beta_y)_{j_a}
        =
        Z_{a j_a}\frac{y_a}{Z_{a j_a}}
        =
        y_a$.
Thus,
\[
        Z\beta_y=y.
\]
This implies that for every \(i\in[m]\),
    $y_i\langle \beta_y,Z_{i,*}\rangle
        =
        y_i(Z\beta_y)_i
        =
        y_i^2
        =
        1$.
Therefore, by \eqref{eq:beta_norm}, the geometric margin
\[
        \min_{i\in[m]}
        \frac{
        y_i\langle \beta_y,Z_{i,*}\rangle
        }{
        \|\beta_y\|_2
        }
        =
        \frac{1}{\|\beta_y\|_2}
        \ge
        \frac{\gamma}{4\sqrt m}.
\]
The proof is complete.
\end{proof}

\begin{remark}
The high-probability event in
\Cref{lem:training_by_isolating_relu_features} depends only on the random
matrix \(G\), the random bias \(\widetilde{\mathbf b}\), and the finite family
\(\Fcal\), not on the labeling \(y\).  Thus, on this event, the same random
ReLU map realizes every binary labeling of \(\Fcal\).
\end{remark}

\subsection{Setup for the Learning Layer}
\label{subsec:learning_layer_setup}

Fix \(k\ge1\) and \(L\ge0\). Let
\[
        f:\Tcal_{L,k}\to\{0,1\}
\]
be any type-level classification function, and define its sign version by
\[
        s_f(\tau):=2f(\tau)-1 \in \{-1, +1\}.
\]
Throughout the rest of this section, whenever \(k\) and \(L\) are fixed, we write
\[
        \Tcal:=\Tcal_{L,k},
        \qquad
        \tau_v:=\tau_v^{(L)}.
\]

A rooted \(k\)-colored-graph distribution is a distribution \(\Dcal\) over
triples \((G,c,v)\), where \(G\) is a finite graph with no isolated vertices,
\(c:V(G)\to[k]\), and \(v\in V(G)\). The set of supported depth-\(L\) Max
neighborhood-unfolding types is defined as
\[
        \operatorname{Supp}_L(\Dcal)
        :=
        \left\{
        \tau\in\Tcal:
        \Pr_{(G,c,v)\sim\Dcal}
        \bigl[\tau_v=\tau\bigr]>0
        \right\}.
\]

Let \(\Dcal\) be a rooted \(k\)-colored-graph distribution. A finite
final-label sample
\[
        \Acal
        =
        \bigl((G_i,c_i,v_i,y_i)\bigr)_{i=1}^n,
        \qquad
        y_i:=f(\tau_{v_i}) \in \{0,1\},
        \qquad
        s_i:=s_f(\tau_{v_i})=2y_i-1,
\]
with each \((G_i,c_i,v_i)\) drawn from the support of \(\Dcal\), is called
depth-\(L\) type-covering if
\[
        \{\tau_{v_i}:i\in[n]\}
        =
        \operatorname{Supp}_L(\Dcal).
\]

For the random-feature construction below, assume \(k\ge2\) and \(L\ge1\).
Fix widths \(d,q\) and a constant \(A_{\mathrm{pre}}>0\), and define
\begin{equation}
\label{eq:learning_layer_scales}
        B_{\mathrm{pre}}
        :=
        d^{L/2}2^{A_{\mathrm{pre}}N_L},
        \qquad
        \gamma_*
        :=
        2^{-2A_{\mathrm{pre}}N_L},
        \qquad
        M_L
        :=
        \frac{4\sqrt{N_L}}{B_{\mathrm{pre}}\gamma_*}.
\end{equation}

Sample the Gaussian Max-GNN layers
\[
        E_{\mathrm{emb}}\in\mathbb R^{d\times k},
        \qquad
        W^{(r)}\in\mathbb R^{d\times 2d}
        \quad (1\le r\le L-1),
\]
with independent standard Gaussian entries. Independently sample
\[
        W^{(L)}\in\mathbb R^{q\times 2d},
        \qquad
        \widetilde{\mathbf b}^{(L)}\in\mathbb R^q,
\]
again with independent standard Gaussian entries. The actual bias vector is
\begin{equation}
\label{eq:scale_bias}
        \mathbf b^{(L)}
        :=
        B_{\mathrm{pre}}\widetilde{\mathbf b}^{(L)}
        \sim \Gauss(0,B_{\mathrm{pre}}^2 I_q).
\end{equation}
For a rooted input \((G,c,v)\), define
\[
        \mathbf z_v
        :=
        \operatorname{ReLU}
        \left(
        W^{(L)}\mathbf h_v^{(L)}
        +
        \mathbf b^{(L)}
        \right)
        \in\mathbb R^q.
\]

Given a final-label sample \(\Acal\), define
\begin{equation}
\label{eq:def_sample_feature_norm}
        S_{\Acal}
        :=
        \sum_{i=1}^n
        \|\mathbf z_{v_i}\|_2^2 .
\end{equation}
Whenever \(S_{\Acal}>0\), define the canonical readout step size
\begin{equation}
\label{eq:def_canonical_stepsize}
        \eta_{\Acal}
        :=
        \frac{4n}{S_{\Acal}}.
\end{equation}

The final-label logistic objective is
\[
        \Lcal_{\log}^{\Acal}(\beta)
        :=
        \frac1n
        \sum_{i=1}^n
        \log\left(
        1+\exp\left(-s_i\langle \beta,\mathbf z_{v_i}\rangle\right)
        \right).
\]

For an initialization \(\beta^{(0)}\in\mathbb R^q\), the canonical full-batch
readout-GD trajectory on \(\Acal\) is defined by
\begin{equation}
\label{eq:def_canonical_readout_gd}
        \beta^{(i+1)}
        =
        \beta^{(i)}
        -
        \eta_{\Acal}
        \nabla \Lcal_{\log}^{\Acal}(\beta^{(i)}),
        \qquad i=0,1,2,\ldots .
\end{equation}

Finally, for \(M>0\), define the iteration threshold
\begin{equation}
\label{eq:def_iteration_threshold}
        \mathsf T_{\Acal}(M)
        :=
        \left\lceil
        \frac{S_{\Acal}}{2\log2}
        \left(
        1+
        M
        \log\left(\frac{4n}{\log2}\right)
        \right)^2
        \right\rceil .
\end{equation}

\subsection[Proof of the informal learning theorem]{Proof of \Cref{thm:informal_gd_succeeds_minimal}}

We are finally ready to prove a quantitative version of
\Cref{thm:informal_gd_succeeds_minimal}.

\begin{theorem}
\label{thm:gd_succeeds_minimal}
Fix \(k\ge2\), \(L\ge1\), and let \(f:\Tcal_{L,k}\to\{0,1\}\)
be any type-level classification function. Let \(\Dcal\) be any rooted
\(k\)-colored-graph distribution. There exist absolute constants
\(A_{\mathrm{pre}},C>0\) such that using the learning-layer construction with
 constants specified as in \eqref{eq:learning_layer_scales}, for every \(\varepsilon\in(0,1)\), if
\begin{equation}
\label{eq:bound_on_d_q}
        d\ge 2^{C N_{L-1}^3}\log\left(\frac4\varepsilon\right),
        \qquad
        q\ge 2^{C N_L^2}\log\left(\frac{4N_L}{\varepsilon}\right),
\end{equation}
then, with probability at least \(1-\varepsilon\) over all random layers, the
following holds.

For every depth-\(L\) type-covering final-label sample \(\Acal\) from
\(\Dcal\) with respect to \(f\), and every initialization satisfying
\(\|\beta^{(0)}\|_2\le1\), including the zero initialization,
the canonical readout-GD trajectory \eqref{eq:def_canonical_readout_gd}
satisfies
\begin{equation}    \label{eq:scale_B}
        \operatorname{sign}
        \left\langle
        \beta^{(t)},\mathbf z_v
        \right\rangle
        =
        s_f(\tau_v)
\end{equation}
for every rooted input \((G,c,v)\) with
\(\tau_v\in\operatorname{Supp}_L(\Dcal)\), and every integer
\(t\ge \mathsf T_{\Acal}(M_L)\).
\end{theorem}

\begin{proof}
We first construct a single random feature event on which every type
labeling admits a bounded-norm separator. We then prove finite-time
classification of every training example and use type coverage to transfer
that conclusion to the support of \(\Dcal\). Set
\[
        \Scal:=\Tcal_{L,k},
        \qquad
        m:=|\Scal|.
\]
Using the full type family makes the event independent of the supported
subset. In particular, \(m\ge2\) because \(k\ge2\), so the argument
also covers distributions supported on just one type.

Apply \Cref{thm:full_layer_bound} at depth \(L\) with failure probability
\(\varepsilon/2\). The stated lower bound on \(d\) in
\eqref{eq:bound_on_d_q} implies the corresponding width requirement in
\Cref{thm:full_layer_bound}, after increasing the absolute constant
\(C\). Hence, with probability at least \(1-\varepsilon/2\), the full
depth-\(L\) type-level pre-activation family
\[
        C_L
        =
        \left(
        \mathbf h_\tau^{(L)}
        \right)_{\tau\in\Tcal_{L,k}}
\]
satisfies
\[
        |C_L|\le N_L,
        \qquad
        \rho(C_L)
        \le
        d^{L/2}2^{A_0N_{L-1}},
        \qquad
        \delta(C_L)
        \ge
        d^{L/2}2^{-A_0N_{L-1}^3}
\]
for an absolute constant \(A_0>0\). The recurrence for \(N_L\) gives
\(N_{L-1}^3/N_L=n^2/2^n\le2\), where \(n=N_{L-1}\ge2\).
Thus choosing \(A_{\mathrm{pre}}\ge2A_0\) ensures, uniformly in
\(k,L\),
        $A_0N_{L-1}^3
        +
        A_{\mathrm{pre}}N_L
        \le
        2A_{\mathrm{pre}}N_L$.
Then, on this event, since \(N_{L-1}\le N_L\),
\[
        \rho(C_L)
        \le
        d^{L/2}2^{A_0N_{L-1}}
        \le
        d^{L/2}2^{A_{\mathrm{pre}}N_L}
        =
        B_{\mathrm{pre}}.
\]

Define the rescaled type-level vectors and family,
\begin{equation}
\label{eq:scale_type_vector}
        \overline{\mathbf h}_\tau^{(L)}
        :=
        \frac{\mathbf h_\tau^{(L)}}{B_{\mathrm{pre}}},
        \quad
        \tau\in\Tcal_{L,k};
        \qquad
        \overline C_{\Scal}
        :=
        \left(
        \overline{\mathbf h}_\tau^{(L)}
        \right)_{\tau\in\Scal}.
\end{equation}
By the definition of \(\gamma_*\) in \eqref{eq:learning_layer_scales},
\[
        \rho(\overline C_{\Scal})\le 1,
        \qquad
        \delta(\overline C_{\Scal})
        \ge
        \frac{\delta(C_L)}{B_{\mathrm{pre}}}
        \ge
        \frac{
        d^{L/2}2^{-A_0N_{L-1}^3}
        }{
        d^{L/2}2^{A_{\mathrm{pre}}N_L}
        }
        \ge
        \gamma_*.
\]
Write \(g_j\) for the \(j\)-th row of \(W^{(L)}\), and write
\(\widetilde b_j^{(L)}\) for the \(j\)-th coordinate of
\(\widetilde{\mathbf b}^{(L)}\). By \eqref{eq:scale_bias},
\[
        \mathbf b^{(L)}
        =
        B_{\mathrm{pre}}\widetilde{\mathbf b}^{(L)}.
\]
For every \(\tau\in\Scal\) and \(j\in[q]\), define the rescaled feature
matrix
\[
        \overline Z_{\tau j}
        :=
        \operatorname{ReLU}
        \left(
        \left\langle
        g_j,\overline{\mathbf h}_\tau^{(L)}
        \right\rangle
        +
        \widetilde b_j^{(L)}
        \right),
\]
and the actual scaled-bias feature matrix
\[
        Z_{\tau j}
        :=
        \operatorname{ReLU}
        \left(
        \left\langle
        g_j,\mathbf h_\tau^{(L)}
        \right\rangle
        +
        b_j^{(L)}
        \right).
\]
Thus, by \eqref{eq:scale_bias} and \eqref{eq:scale_type_vector},
\[
        Z
        =
        B_{\mathrm{pre}}\overline Z.
\]
We regard \(Z\) and \(\overline Z\) as matrices whose rows are indexed by
\(\Scal\). Thus, for \(\beta\in\mathbb R^q\), we write
\[
        (Z\beta)_\tau
        :=
        \sum_{j=1}^q Z_{\tau j}\beta_j,
        \qquad
        \tau\in\Scal.
\]

Conditioned on the Max-GNN event above, apply
\Cref{lem:training_by_isolating_relu_features} to
\(\overline C_{\Scal}\) with
\[
        \rho=1,
        \qquad
        \gamma=\gamma_*,
        \qquad
        m=|\Scal|
        \le
        |\Tcal_{L,k}|
        \le
        N_L.
\]
Here the upper bound for \(m\) follows from
\Cref{fact:type_count_upper_bound}. To check the required ReLU width,
the logarithm of the inverse isolation-probability bound satisfies
\[
 \log_2(p_{\mathrm{iso}}^{-1})
 \le O(m+1)+\frac m2\log_2m
             +(m+1)(1+2A_{\mathrm{pre}}N_L)
 =O(N_L^2).
\]
Thus, after increasing the absolute constant \(C\), the stated bound
on \(q\) satisfies \Cref{lem:training_by_isolating_relu_features}
with failure probability \(\varepsilon/2\). Therefore, with
conditional probability at least \(1-\varepsilon/2\), the rescaled feature
matrix \(\overline Z\) linearly shatters the full type family. More
precisely, for every type-level sign labeling
\(a=(a_\tau)_{\tau\in\Scal}\), there exists
\(\overline\beta_a\in\mathbb R^q\) such that
\[
        \overline Z\,\overline\beta_a=a,
        \qquad
        \|\overline\beta_a\|_2
        \le
        \frac{4\sqrt m}{\gamma_*}
        \le
        \frac{4\sqrt{N_L}}{\gamma_*}.
\]
Consequently, for the actual scaled-bias feature matrix \(Z\), the vector
\[
        \beta_a
        :=
        \frac{\overline\beta_a}{B_{\mathrm{pre}}}
\]
satisfies
\begin{equation}
\label{eq:Z_beta}
        Z\beta_a=a,
        \qquad
        \|\beta_a\|_2
        \le
        \frac{4\sqrt{N_L}}{B_{\mathrm{pre}}\gamma_*}
        =
        M_L .
\end{equation}

Combining the Max-GNN event and the ReLU-layer event by a union bound, with
probability at least \(1-\varepsilon\), the following holds: for every sign
labeling of all depth-\(L\) types, there exists a type-level
separator with exact unit signed margin and norm at most \(M_L\).

Now fix the target sign vector
\[
        s:=\bigl(s_f(\tau)\bigr)_{\tau\in\Scal}.
\]
Let \(\beta_s\) be the corresponding readout vector from
\eqref{eq:Z_beta}. Then
\[
        (Z\beta_s)_\tau=s_f(\tau),
        \qquad
        \forall \tau\in\Scal,
        \qquad
        \|\beta_s\|_2\le M_L .
\]
In particular, \(S_{\Acal}>0\) on this event, so the canonical step size
\(\eta_{\Acal}=4n/S_{\Acal}\) is well-defined.

Consider now any nonempty final-label sample consistent with \(f\).
Type coverage will be used only in the last step of the proof.
For every sample point, let
\[
        \tau_i:=\tau_{v_i}.
\]
By the definition of \(Z\), for every \(j\in[q]\),
\[
        (\mathbf z_{v_i})_j
        =
        Z_{\tau_i j}.
\]
Moreover,
\[
        s_i=s_f(\tau_i).
\]
Therefore
\[
        \left\langle
        \beta_s,\mathbf z_{v_i}
        \right\rangle
        =
        \sum_{j=1}^q (\beta_s)_jZ_{\tau_i j}
        =
        (Z\beta_s)_{\tau_i}
        =
        s_f(\tau_i)
        =
        s_i .
\]
Hence
\[
        s_i
        \left\langle
        \beta_s,
        \mathbf z_{v_i}
        \right\rangle
        =
        1,
        \qquad
        i=1,\ldots,n.
\]

Define
        $\ell(u):=\log(1+\exp(-u))$.
Then
\[
        \ell''(u)
        =
        \frac{e^u}{(1+e^u)^2}
        \le
        \frac14,
        \qquad
        u\in\mathbb R.
\]
Thus, for every \(\beta\in\mathbb R^q\),
\[
        \nabla^2\Lcal_{\log}^{\Acal}(\beta)
        =
        \frac1n
        \sum_{i=1}^n
        \ell''
        \left(
        s_i\langle \beta,\mathbf z_{v_i}\rangle
        \right)
        \mathbf z_{v_i}\mathbf z_{v_i}^{\top}
        \preceq
        \frac1{4n}
        \sum_{i=1}^n
        \mathbf z_{v_i}\mathbf z_{v_i}^{\top}
        \preceq
        \frac{S_{\Acal}}{4n}I_q .
\]
Therefore, \(\Lcal_{\log}^{\Acal}\) is \(H_{\Acal}\)-smooth with
\[
        H_{\Acal}:=\frac{S_{\Acal}}{4n},
\]
and the chosen step size
\[
        \eta_{\Acal}=\frac{4n}{S_{\Acal}}
\]
is exactly \(1/H_{\Acal}\). The standard comparison inequality for convex smooth gradient descent
\cite[Chapter~2]{nesterov2018lectures} gives, for every
\(u\in\mathbb R^q\) and every \(t\ge1\),
\begin{equation}
\label{eq:bound_on_logistic}
        \Lcal_{\log}^{\Acal}(\beta^{(t)})
        -
        \Lcal_{\log}^{\Acal}(u)
        \le
        \frac{
        \|\beta^{(0)}-u\|_2^2
        }{
        2\eta_{\Acal}t
        }.
\end{equation}
For completeness, write \(F=\Lcal_{\log}^{\Acal}\),
\(\eta=\eta_{\Acal}\), and \(x^+=x-\eta\nabla F(x)\).
Convexity and \(\eta\le1/H_{\Acal}\) imply
\[
 F(x^+)-F(u)
 \le\langle\nabla F(x),x-u\rangle
                -\frac\eta2\|\nabla F(x)\|_2^2
 =\frac{\|x-u\|_2^2-\|x^+-u\|_2^2}{2\eta}.
\]
Sum along the iterates and use the nonincreasing objective values to
obtain \eqref{eq:bound_on_logistic}. In particular, this argument does
not assume that the logistic objective attains its infimum.

Set
\[
        a_n:=\log\left(\frac{4n}{\log2}\right),
        \qquad
        u:=a_n\beta_s.
\]
Since
\[
        s_i
        \left\langle
        \beta_s,
        \mathbf z_{v_i}
        \right\rangle
        =
        1
        \qquad
        \forall i\in[n],
\]
we have
\begin{equation}
\label{eq:bound_on_logistic_2}
        \Lcal_{\log}^{\Acal}(u)
        =
        \Lcal_{\log}^{\Acal}(a_n\beta_s)
        =
        \log(1+e^{-a_n})
        \le
        e^{-a_n}
        =
        \frac{\log2}{4n}.
\end{equation}
Moreover, because \(\|\beta^{(0)}\|_2\le1\) and
\(\|\beta_s\|_2\le M_L\),
\begin{equation}
\label{eq:bound_on_logistic_3}
        \|\beta^{(0)}-u\|_2
        =
        \|\beta^{(0)}-a_n\beta_s\|_2
        \le
        1+a_nM_L.
\end{equation}
Thus, for every \(t\ge \mathsf T_{\Acal}(M_L)\), by
\eqref{eq:bound_on_logistic}, \eqref{eq:bound_on_logistic_2}, and
\eqref{eq:bound_on_logistic_3},
\[
        \Lcal_{\log}^{\Acal}(\beta^{(t)})
        \le
        \frac{\log2}{4n}
        +
        \frac{(1+a_nM_L)^2}{2\eta_{\Acal}t}
        \le
        \frac{\log2}{4n}
        +
        \frac{\log2}{4n}
        <
        \frac{\log2}{n},
\]
where we used the definitions of \(\mathsf T_{\Acal}(M_L)\) and
\(\eta_{\Acal}\) from the learning-layer setup.

If some training margin were nonpositive, then for some \(i\),
\[
        s_i
        \left\langle
        \beta^{(t)},
        \mathbf z_{v_i}
        \right\rangle
        \le0.
\]
The corresponding logistic-loss term would be at least \(\log2\), and hence
the average loss would be at least \((\log2)/n\), contradicting the bound
above. Therefore, for every \(t\ge \mathsf T_{\Acal}(M_L)\),
\[
        s_i
        \left\langle
        \beta^{(t)},
        \mathbf z_{v_i}
        \right\rangle
        >0,
        \qquad
        i=1,\ldots,n.
\]
Equivalently,
\[
        \operatorname{sign}
        \left\langle
        \beta^{(t)},\mathbf z_{v_i}
        \right\rangle
        =
        s_i,
        \qquad
        i=1,\ldots,n.
\]

Finally, fix any rooted input \((G,c,v)\) whose depth-\(L\) type is
supported by \(\Dcal\), and let
\[
        \tau:=\tau_v\in\Scal.
\]
Since the training sample is depth-\(L\) type-covering, there exists
\(i\in[n]\) such that
\[
        \tau_{v_i}=\tau.
\]
Vertices with the same depth-\(L\) type have the same final ReLU feature
vector, and their target labels under \(f\) agree. Therefore
\[
        \mathbf z_v=\mathbf z_{v_i},
        \qquad
        s_f(\tau_v)
        =
        s_f(\tau_{v_i})
        =
        s_i.
\]
Hence, for every \(t\ge \mathsf T_{\Acal}(M_L)\),
\[
        \operatorname{sign}
        \left\langle
        \beta^{(t)},\mathbf z_v
        \right\rangle
        =
        \operatorname{sign}
        \left\langle
        \beta^{(t)},\mathbf z_{v_i}
        \right\rangle
        =
        s_i
        =
        s_f(\tau_v).
\]
This proves correctness on every supported depth-\(L\) type.
\end{proof}
\begin{remark}
    For the colorful \(k\)-path endpoint task, take \(L=k-1\) and define
\[
        f_{\mathrm{cp}}(\tau)
        :=
        \mathbf 1\left[
        \exists\text{ a permutation }(a_1,\ldots,a_k)\text{ of }[k]
        \text{ such that }
        (a_1,\ldots,a_k)\in\mathsf{Seq}(\tau)
        \right].
\]
By \Cref{lem:colorful_path_determined_by_tree},
\(f_{\mathrm{cp}}(\tau_v^{(k-1)})=f_k(G,c,v)\). Thus
\Cref{thm:gd_succeeds_minimal} implies
\Cref{thm:informal_gd_succeeds_minimal}.
\end{remark}

\subsection{Independent samples and the role of type coverage}
\label{sec:sample_consequences}

Type coverage is a sufficient condition for exact correctness on an entire
support. It is not needed to obtain a small distributional error from
independent examples. The following direct consequence separates these two
claims. Write
\[
 R_{\Dcal}(\widehat f)
 :=\Pr_{(G,c,v)\sim\Dcal}
       [\widehat f(G,c,v)\ne f(\tau_v^{(L)})].
\]

\begin{corollary}[Learning from independent final-label examples]
\label{cor:iid_type_learning}
Use the architecture, width bound, initialization, and readout step size of
\Cref{thm:gd_succeeds_minimal}. Let
\(m=|\operatorname{Supp}_L(\Dcal)|\), and draw \(n\ge1\) independent
examples from \(\Dcal\), with labels given by \(f\), independently of
the random network. For \(\alpha,\delta\in(0,1)\), if
\[
 n\ge\frac{m\log2+\log(1/\delta)}{\alpha},
\]
then, with probability at least \(1-\varepsilon-\delta\) over the
network and sample, every iterate with
\(t\ge\mathsf T_{\Acal}(M_L)\) satisfies
\(R_{\Dcal}(\widehat f_{\beta^{(t)}})\le\alpha\).
No type-coverage assumption is imposed on this sample.
\end{corollary}
\begin{proof}
We combine training consistency with a finite-class probability bound.
The proof of \Cref{thm:gd_succeeds_minimal}, before its last transfer
step, proves strict positive margin on every example of any consistent
sample, on a random-feature event of probability at least
\(1-\varepsilon\). Thus all iterates past the stated threshold are
consistent with the sample on this event.

There are at most \(2^m\) binary functions on the supported types.
For any one with error greater than \(\alpha\), the probability that
all \(n\) examples avoid its error set is at most
\((1-\alpha)^n\le e^{-\alpha n}\). A union bound shows that the
probability that any such function is consistent is at most
\(2^m e^{-\alpha n}\le\delta\). This statement holds simultaneously
for all classifiers determined by the supported types, including every
data-dependent GD iterate. Combining the two events proves the claim.
This is the usual finite-class consistency argument
\cite{shalev2014understanding}.
\end{proof}

For exact coverage, let \(p_\tau\) be the probability of supported type
\(\tau\), and put \(p_{\min}=\min_\tau p_\tau>0\). The probability
that an independent sample misses any supported type is at most
\[
 \sum_{\tau}(1-p_\tau)^n\le m e^{-np_{\min}}.
\]
Thus \(n\ge p_{\min}^{-1}\log(m/\delta)\) suffices for coverage
with probability at least \(1-\delta\). Both this bound and the width
bound can be very large. The theorem gives a representation and
optimization guarantee for arbitrary type labels; it does not establish
efficient learning of every such function. Some restriction is necessary
to predict an unobserved type's arbitrary label: two target functions can
agree on every observed type and disagree on that type. The structured
targets in \Cref{cor:colorful_tree_application,cor:reachability_game_application}
motivate looking for guarantees that
use more than this worst-case finite-class argument.

The dependence on the number of types has a statistical obstruction of
its own. Fix \(m\ge2\) distinct realizable types, choose one rooted graph
for each, and let \(\Dcal\) be uniform on these representatives. For any
learner using \(n\) independent labeled examples,
\[
 \max_f\ \mathbb E\bigl[R_{\Dcal}(\widehat f)\bigr]
       \ge \frac12\left(1-\frac1m\right)^n,
\]
where the maximum is over all binary labels on these types and the
expectation includes the sample and any learner randomness. To see this,
first choose the \(m\) labels as independent fair bits. A particular type
is absent from the sample with probability \((1-1/m)^n\); conditional on
its absence, its label is still an independent fair bit, so every
prediction has error probability \(1/2\). Average over the types and then
over the random target. At least one fixed target attains this average
lower bound. Thus guaranteeing a fixed expected error below \(1/2\)
for every target requires \(\Omega(m)\) examples, regardless of the
network or optimizer. Smaller sample bounds must exploit restrictions
on the target or its input distribution.

\section{Discussion and Future Work}
\label{sec:discussion}

Small-scale experiments on colorful paths suggest that training the
intermediate layers can achieve comparable accuracy at smaller widths than
training only the readout. An open problem is to prove a final-label
learning guarantee for jointly training the intermediate parameters and
readout on colorful \(k\)-path, with hidden width \(d\) substantially below
the universal sufficient bound in \eqref{eq:bound_on_d_q}.

\section*{Acknowledgement}
The authors used ChatGPT and Gemini to assist with language editing,
terminology revisions, literature searches, and the formulation of proof
strategies. AI-assisted outputs served as draft suggestions. The authors are
responsible for the mathematical statements, proofs, citations, and final
text, and for the integrity, accuracy, originality, and copyright
compliance of the final submission.

\appendix
\section{A  Proof of the Tower Width Lower Bound}
\label{app:tower}

We prove the lower bound by making every member of a large neighbor-type
set essential to a single binary answer. The only fact about max pooling
we need is that deleting an input can change a coordinate only when that
input is its unique maximizer; this is also the counting principle behind
PointNet's critical-set bound~\cite[Theorem~2]{qi2017pointnet}.

Allow arbitrary shared deterministic maps and real-valued states:
\begin{equation}
\label{app:eq:max_update}
 x_v^{(0)}=F_0(c(v)),\qquad
 x_v^{(r)}=F_r\left(x_v^{(r-1)},
                    \max_{u\in N(v)}x_u^{(r-1)}\right)
 \quad(1\le r<L).
\end{equation}
The final predictor may be any function of
\((x_v^{(L-1)},\max_{u\in N(v)}x_u^{(L-1)})\), where
\(x_v^{(L-1)}\in\mathbb R^{d_{L-1}}\). As in
\Cref{lem:maxgnn_representation_determined_by_type}, induction shows that
\(x_v^{(r)}\) depends only on \(\tau_v^{(r)}\); linearity is unnecessary.

\paragraph{A family of trees.}
Fix \(k\ge3\), use colors \(a,b_1,\ldots,b_{k-1}\), and let
\(\mathcal C_0\) be the nonempty subsets of \(\{b_1,\ldots,b_{k-1}\}\).
Recursively let \(\mathcal C_{s+1}\) be the nonempty subsets of
\(\mathcal C_s\). Their sizes satisfy
\begin{equation}
\label{app:eq:capacity}
 M_0=2^{k-1}-1,\qquad M_{s+1}=2^{M_s}-1.
\end{equation}
For \(C\in\mathcal C_0\), let \(H_0(C)\) be a tree with an
\(a\)-colored root and one leaf of each color in \(C\). For
\(C\in\mathcal C_s\), \(s\ge1\), form \(H_s(C)\) by joining a new
\(a\)-colored root to the roots of fresh copies of \(H_{s-1}(D)\),
\(D\in C\). Finally, for nonempty \(I\subseteq\mathcal C_{L-2}\),
let \(G_I\) have a new \(a\)-colored root \(v_I\) joined to one copy
of \(H_{L-2}(C)\) for each \(C\in I\). All edges are undirected, and
these trees have no isolated vertices.

\begin{lemma}[The branch types are independent of the other branches]
\label{app:lem:branch_types}
All roots \(v_I\) have the same depth-\((L-1)\) type. Each branch root
has a depth-\((L-1)\) type determined only by its code
\(C\in\mathcal C_{L-2}\), and distinct codes have distinct types.
Consequently, the depth-\(L\) type of \(v_I\) determines \(I\).
\end{lemma}
\begin{proof}
We compute the first type at which each code is visible. Set
\(\theta_0=a\) and \(\theta_{r+1}=(\theta_r,\{\theta_r\})\).
Call a root of \(H_s(C)\) a rank-\(s\) vertex and give \(v_I\)
rank \(L-1\). A rank-\(s\) vertex has type \(\theta_r\) whenever
\(r\le s\): induction on \(r\) uses the fact that its children have
rank \(s-1\), its parent, if present, has rank \(s+1\), and every
neighbor has the common preceding type. Thus the root of an attached
\(H_s(C)\) first sees its code at depth \(s+1\), with type
\[
 \zeta_0(C)=(a,\{a\}\cup C),\qquad
 \zeta_s(C)=\left(\theta_s,
       \{\theta_s\}\cup\{\zeta_{s-1}(D):D\in C\}\right)
       \quad(s\ge1).
\]
The extra type \(\theta_s\) comes from its parent. Induction shows that
\(\zeta_s\) is injective and never equals \(\theta_{s+1}\): its
nonempty set of child-code types is recoverable after removing the parent
type. These formulas are independent of \(I\), and give
\[
 \tau_{v_I}^{(L-1)}=\theta_{L-1},\qquad
 \tau_{v_I}^{(L)}=
   \left(\theta_{L-1},\{\zeta_{L-2}(C):C\in I\}\right).
\]
The last expression determines \(I\), proving the claim.
\end{proof}

\begin{theorem}[An unconditional tower width lower bound]
\label{app:thm:width}
For every \(k\ge3\) and \(L\ge2\), there is a binary depth-\(L\)
type function such that every network of the form
\eqref{app:eq:max_update} computing it on all \(k\)-colored graphs with
no isolated vertices satisfies
\[
 d_{L-1}\ge M_{L-2}\ge\twr_{L-1}(k-2)+1.
\]
\end{theorem}
\begin{proof}
We force one distinct coordinate for each of the \(M=M_{L-2}\) branch
types. Label \(\tau_{v_I}^{(L)}\) by \(|I|\bmod2\), and all other
types by zero. This is well-defined by \Cref{app:lem:branch_types}.
Compare \(G_{\mathcal C_{L-2}}\) with each tree obtained by deleting
one branch; the remaining set is nonempty since \(M\ge3\).
The root's preceding state is a common vector \(x_*\), and every
surviving branch \(C\) has a fixed state \(z_C\in\mathbb R^{d_{L-1}}\)
independent of the deletion. The parity label flips, so deleting \(z_C\)
must change \(\max_D z_D\). Hence \(z_C\) is the unique maximizer
in at least one coordinate. Distinct branches need distinct such
coordinates, giving \(d_{L-1}\ge M\). Finally,
\(M_0=2^{k-1}-1\ge2^{k-2}+1\), and
\[
 M_s\ge\twr_{s+1}(k-2)+1
 \quad\Longrightarrow\quad
 M_{s+1}\ge2^{\twr_{s+1}(k-2)+1}-1
             \ge\twr_{s+2}(k-2)+1.
\]
Induction proves the tower estimate and
\Cref{thm:informal_tower_lower_bound}.
\end{proof}

\begin{corollary}[The obstruction persists at constant error]
\label{app:cor:parity_distribution}
Put probability \(1/2\) on the full-set tree and \(1/(2M)\) on each
single-branch deletion. For the parity target above, every such network
of penultimate width \(d\) has classification error at least
\[
 \frac12\max\{0,1-d/M\}.
\]
Thus error at most \(\alpha<1/2\) requires \(d\ge(1-2\alpha)M\).
\end{corollary}
\begin{proof}
We count deletions with the same prediction as the full-set tree.
Choose one maximizing branch per coordinate. Deleting any branch outside
these at most \(d\) choices leaves the maximum unchanged, and
\Cref{app:lem:branch_types} keeps all other inputs fixed. If the full-set
prediction is wrong, the error is at least \(1/2\); otherwise at least
\(M-d\) deletions have the wrong parity prediction. Their total mass gives
the stated bound.
\end{proof}

The distribution is fixed independently of the trained parameters, so the
bound applies after any training procedure. The construction uses graphs
of unrestricted size and degree and concerns a worst-case type labeling;
it does not assert a tower lower bound for colorful \(k\)-path.

% Bibliography
\begingroup
\small
\let\originalthebibliography\thebibliography
\renewcommand{\thebibliography}[1]{%
  \originalthebibliography{#1}\setlength{\itemsep}{0pt}}
\bibliographystyle{alpha}
\bibliography{main_v9_revised}
\endgroup

\end{document}